\documentclass{amsart}
\usepackage{amsaddr}

\usepackage{booktabs}       
\usepackage{arydshln}
\RequirePackage{amsthm,amsmath,amsfonts,amssymb}
\RequirePackage[authoryear]{natbib}
\RequirePackage[colorlinks,citecolor=blue,urlcolor=blue,backref=page,backref=page]{hyperref}
\usepackage{thmtools}
\RequirePackage{graphicx}
\usepackage{placeins}
\usepackage{subcaption}

\usepackage[ruled,noline,linesnumbered]{algorithm2e}
\SetKwInput{KwInput}{Input}
\SetKwInput{KwOutput}{Output}
\SetKw{KwIn}{in}
\SetEndCharOfAlgoLine{}

\DeclareMathOperator{\V}{\mathbb{V}}

\newcommand{\floor}[1]{\left\lfloor #1 \right\rfloor}

\newtheorem{lemma}{Lemma}
\newtheorem{remark}{Remark}

\newtheorem{corollary}{Corollary}
\theoremstyle{definition}
\newtheorem{assumption}{Assumption}

\theoremstyle{plain}

\begin{document}

\title[High-dimensional Variational Inference With R\'enyi Divergences]{Annealed Adaptive R\'enyi Divergence for High-dimensional Variational Inference}

\author{Daniel Andrade}
\address{School of Informatics and Data Science, Hiroshima University}
\email{andrade@hiroshima-u.ac.jp}

\begin{abstract}
In Bayesian inference, variational methods based on the reverse Kullback--Leibler (KL) divergence are popular because they are easy to use and scale well to high dimensions.
However, even with flexible variational distributions like normalizing flows, the reverse KL sometimes suffers from mode collapse and consequently fails to provide accurate approximations of multi-modal posteriors. Several recent works therefore propose to train normalizing flows with the forward KL.
In this work, we analyze the variance of the path gradient estimators for the scaled R\'enyi divergence, which generalizes both the reverse and forward KL divergences.
Furthermore, we investigate the path gradient estimator's signal-to-noise ratio (SNR) in the regime of high dimensions and show
how annealing and dynamic adjustment of the R\'enyi divergence can improve the SNR.
In particular, in order to both stabilize SNR and mitigate mode collapse, we propose to combine the adaptive R\'enyi divergence with a fixed annealing scheme that can enable the R\'enyi divergence to stay closer to the forward KL, while guaranteeing that training finishes in a pre-defined number of iterations.
Experiments on high-dimensional multi-modal Bayesian posterior distributions confirm the usefulness of our proposed method.
\end{abstract}

\maketitle

\section{Introduction}
\label{sec:intro}

Arguably the two most popular methods for Bayesian inference are Markov chain Monte Carlo (MCMC) and variational inference (VI).
In the most common setting, VI minimizes the reverse Kullback--Leibler (KL) divergence between a Gaussian approximation family and the posterior distribution.
Traditionally, VI is considered to be a computationally cheap alternative to MCMC, at the cost of a less accurate approximation to the true posterior distribution \citep{Blei2017,Zhang2018}.
However, recently developed flexible variational approximations based on normalizing flows can, in principle, approximate any posterior distribution arbitrarily well \citep{Koehler2021}.

In practice, training normalizing flows with the reverse KL can still suffer from mode collapse, which refers to the phenomenon in which the reverse KL focuses on only one mode instead of approximating all (distant) modes \citep{Vaitl2022}.
As a remedy, several recent works propose to use the forward KL \citep{jerfel2021variational,Vaitl2022,Schopmans2025}. 
The forward KL has the important advantage that it does not suffer from mode collapse, and, as a consequence, 
the resulting posterior approximation tends to cover all high-density areas of the true posterior.
The latter is important for estimating normalization constants with importance sampling, and, in particular, for the estimation of the marginal likelihood, which is pivotal in Bayesian hypothesis testing \citep{Kass1995}.

In this work, we propose the $\alpha$-scaled R\'enyi divergence, which generalizes both the reverse and forward KL divergences.
In particular, we analyze the signal-to-noise ratio (SNR) of the path gradient estimators for the R\'enyi divergence and show theoretically and experimentally that adaptively changing $\alpha$ can be beneficial to stabilize training.
We focus on the path gradient estimator because, in contrast to that of the ordinary gradient estimator, its variance is guaranteed to vanish when the variational approximation approaches the posterior.
Empirically, the path gradient estimator is also often superior \citep{Roeder2017,Vaitl2022,Andrade2024b}.

We provide a theoretical analysis of our proposed path gradient estimator, showing that, for high-dimensional posterior distributions, the SNR can degrade exponentially fast as the number of dimensions increases.
Empirically, \citet{Wang2025AdaptiveAnnealing} observed instability in forward-KL training even for low-dimensional problems and proposed an adaptive annealing scheme that controls the effective sample size (ESS) of the importance weights. Under certain assumptions, bounding the ESS can directly control the SNR.
However, a critical disadvantage of their adaptive annealing scheme is that it provides no guarantees on when training will finish.
For challenging high-dimensional distributions, training might not finish within a reasonable computational budget.

As a remedy, we propose to use the $\alpha$-scaled R\'enyi divergence with a fixed annealing scheme, and instead control the ESS by adaptively changing $\alpha$.
This has the effect that when the step size of the annealing scheme is too large, a smaller $\alpha$ (closer to reverse KL) will be chosen to stabilize training,
whereas for sufficiently small step sizes, a larger $\alpha$ (closer to forward KL) will be chosen.
The proposed method has the advantage that (1) training is guaranteed to finish in a pre-defined number of iterations, and (2) for a larger maximum number of training iterations (computational budget), $\alpha$ approaches $1$, leading to improved coverage for multi-modal target distributions.

Our experiments on high-dimensional multi-modal Bayesian posteriors show that, for the same computational budget, the proposed method can provide better approximations to the posterior distributions than those obtained by training with either the reverse or the forward KL divergence. In particular, the proposed method leads to improved estimates of the marginal likelihood.

Our main contributions are as follows:
\begingroup
\setlength{\listisep}{3pt} 
\begin{enumerate}
\item We analyze how the SNR of the path gradient estimator for the $\alpha$-scaled R\'enyi divergence depends on the target distribution's dimension $d$.
In particular, our analysis shows that the forward KL's signal-to-noise ratio decreases exponentially fast with dimension $d$.
\item We propose an adaptively chosen $\alpha$-scaled R\'enyi divergence with a fixed annealing scheme for high-dimensional variational inference and show theoretically that this scheme can stabilize gradient estimates.
\item We conduct experiments on a synthetic target distribution and three high-dimensional multi-modal Bayesian models, demonstrating the proposed method's favorable performance on marginal likelihood estimation.
\end{enumerate}
\endgroup

All non-trivial proofs are deferred to the appendix. The source code for reproducing all experiments is attached to this submission and will be made publicly available after acceptance.

\subsection{Organization} 
The remaining article is structured as follows.
In the next section, we provide a brief background on variational inference and normalizing flows.  
In Section \ref{sec_background_proposed_renyi}, we describe our definition of the $\alpha$-scaled R\'enyi divergence, the properties that make it suitable as a variational training objective, and its path gradient estimator.
Section \ref{sec_variance_analysis} describes our high-dimensional analysis of the R\'enyi divergence's path gradient estimator and discusses the influence of $\alpha$ on the SNR.
Section \ref{sec_alpha_adaptive_annealing} describes our proposed method that uses annealing and an adaptively chosen R\'enyi divergence for stabilizing training. In Section \ref{sec_experiments}, we describe our numerical experiments and results.
In Section \ref{sec_related_works}, we provide a more detailed discussion of related works and connections to previously proposed divergences for variational inference. Finally, in Section \ref{sec_conclusions}, we summarize our findings and conclusions.

\section{Background on Bayesian Inference and Normalizing Flows} \label{sec_background}

In Bayesian statistics we require an estimate of the posterior distribution 
\begin{align*} 
	p(\boldsymbol{\theta} | D) = \frac{p(\boldsymbol{\theta}, D)}{p(D)} \, , 
\end{align*}
where $p(\boldsymbol{\theta}, D)$ is the density of the joint distribution of model parameters $\boldsymbol{\theta} \in \mathbb{R}^d$ and data $D$, and the normalization constant $p(D)$ is called the marginal likelihood.

Here in this work, we consider normalizing flows for approximating the posterior distribution using
\begin{align*}
	\mathbf{z} &\sim q_0 \, , \\
	f_{\boldsymbol{\eta}}(\mathbf{z}) &\sim q_{\boldsymbol{\eta}} \, , 
\end{align*}
i.e. we first sample $\mathbf{z}$ from a base distribution $q_0$, and then use $f_{\boldsymbol{\eta}}(\mathbf{z})$ as a sample from the approximate posterior $q_{\boldsymbol{\eta}}$. 
Assuming that $f : \mathbb{R}^d \rightarrow \mathbb{R}^d$ is a smooth bijective function, the density of the variational approximation is given by  
\begin{align*}
	q_{\boldsymbol{\eta}} (f_{\boldsymbol{\eta}}(\mathbf{z})) = q_0 (\mathbf{z})  | \det (J_f (\mathbf{z}) ) |^{-1}  \, , 
\end{align*}
where $J_f (\mathbf{z}) \in \mathbb{R}^{d \times d}$ is the Jacobian (matrix with all partial derivatives) of $f_{\boldsymbol{\eta}}$ evaluated at point $\mathbf{z}$. 

Using the law of the unconscious statistician, for some function $g$, we get 
\begin{align} \label{eq_unconscious_statistician}
	\mathbb{E}_{q_{\boldsymbol{\eta}}} \Big[ g(\boldsymbol{\theta}) \Big]  
	= \mathbb{E}_{q_0} \Big[ g(f_{\boldsymbol{\eta}}(\mathbf{z})) \Big] \, .
\end{align}
In particular, setting $g(\boldsymbol{\theta}) := \frac{p(\boldsymbol{\theta}, D)} {q_{\boldsymbol{\eta}}(\boldsymbol{\theta})}$ allows us to estimate the marginal likelihood $p(D)$, and this way enables us to estimate Bayes factors. Moreover, the identity in Equation \eqref{eq_unconscious_statistician} allows us to use samples from the base distribution $q_0$ to estimate gradients with respect to $\boldsymbol{\eta}$. In the next section, we explain how this allows us to minimize the R\'enyi divergence between $p_*$ and $q_{\boldsymbol{\eta}}$ through samples from $q_0$.

\section{R\'enyi Divergence} \label{sec_background_proposed_renyi}

The R\'enyi divergence, introduced by \citet{Renyi1961} and analyzed by \citet{Li2016}, is a family of divergences indexed by a real-valued parameter $\alpha$.
Our formulation differs from that of \citet{Li2016} in that we use the forward orientation and scale the usual R\'enyi divergence by $1/\alpha$. That is, we define
\begin{align} \label{eq:renyi_divergence}
    D_\alpha(p_* \Vert q_{\boldsymbol\eta})
    &:=\frac{1}{\alpha(\alpha-1)}
    \log\int p_*(\boldsymbol\theta)^\alpha
        q_{\boldsymbol\eta}(\boldsymbol\theta)^{1-\alpha}
        \,d\boldsymbol\theta \, ,
\end{align}
for $0 < \alpha < 1$.
We extend our definition of the R\'enyi divergence to $0 \leq \alpha \leq1$ by defining $D_0(p_* \Vert q_{\boldsymbol\eta}) := \mathrm{KL}(q_{\boldsymbol\eta}\Vert p_*)$ and
$D_1(p_* \Vert q_{\boldsymbol\eta}) := \mathrm{KL}(p_*\Vert q_{\boldsymbol\eta})$.
Thus, at $\alpha=0$, the scaled R\'enyi divergence equals the reverse KL, and at $\alpha = 1$, it equals the forward KL. The following proposition justifies this extension.

\begin{restatable}{proposition}{renyiKlEndpoints} 
\label{thm:renyi_kl_endpoints}
Let $p_*$ and $q_{\boldsymbol\eta}$ be positive probability densities on a
common support, and suppose that both
$\mathrm{KL}(q_{\boldsymbol\eta}\Vert p_*)$ and
$\mathrm{KL}(p_*\Vert q_{\boldsymbol\eta})$ are finite.  Then the divergence
in Equation~\eqref{eq:renyi_divergence} satisfies
\begin{align*}
    \lim_{\alpha\downarrow0}D_\alpha(p_*\Vert q_{\boldsymbol\eta})
    &=\mathrm{KL}(q_{\boldsymbol\eta}\Vert p_*) \, ,  \text{and} \\
    \lim_{\alpha\uparrow1}D_\alpha(p_*\Vert q_{\boldsymbol\eta})
    &=\mathrm{KL}(p_*\Vert q_{\boldsymbol\eta}).
\end{align*}
\end{restatable}

We provide all proofs in Appendix~\ref{app:proofs}.

The R\'enyi divergence is nonnegative, is zero exactly when the two densities are identical, and is asymmetric in general (see, e.g., Proposition~2 of \citet{Li2016}).

\begin{remark}[Relation to the $\alpha$-divergence]
\label{rem_renyi_vs_alpha_divergence}
Closely related to the R\'enyi divergence is the $\alpha$-divergence of \citet{Amari1985},
which, in the parameterization of \citet{Minka2005}, is defined as 
\begin{align*}
    D^{\mathrm{A}}_\alpha(p_*\Vert q_{\boldsymbol\eta})
    &:=\frac{1}{\alpha(1-\alpha)}
    \int \Bigl(\alpha\, p_*(\boldsymbol\theta)
        +(1-\alpha)\, q_{\boldsymbol\eta}(\boldsymbol\theta)
        -p_*(\boldsymbol\theta)^\alpha
         q_{\boldsymbol\eta}(\boldsymbol\theta)^{1-\alpha}\Bigr)
    \,d\boldsymbol\theta \, .
\end{align*}
Assume $0<\alpha<1$ and define
$I_\alpha:=\int p_*(\boldsymbol\theta)^\alpha q_{\boldsymbol\eta}(\boldsymbol\theta)^{1-\alpha}\,d\boldsymbol\theta$
and $c_\alpha:=\alpha(1-\alpha)>0$. Then
$D^{\mathrm{A}}_\alpha(p_*\Vert q_{\boldsymbol\eta})=(1-I_\alpha)/c_\alpha$,
whereas
$D_\alpha(p_*\Vert q_{\boldsymbol\eta})=-\log(I_\alpha)/c_\alpha$.
Therefore, for a fixed $\alpha$, the minimizer $\hat{\boldsymbol\eta} := \operatorname*{arg\,min}_{\boldsymbol\eta} D_\alpha(p_* \Vert q_{\boldsymbol\eta})$ of the R\'enyi divergence and the minimizer $\hat{\boldsymbol\eta}^A := \operatorname*{arg\,min}_{\boldsymbol\eta} D_\alpha^A(p_* \Vert q_{\boldsymbol\eta})$ of the $\alpha$-divergence satisfy $\hat{\boldsymbol\eta} = \hat{\boldsymbol\eta}^A$.
\end{remark}

\subsection{Variational Inference with the Path Gradient of the R\'enyi Divergence}
For variational inference, we minimize the R\'enyi divergence by finding
\begin{align*} 
 \hat{\boldsymbol\eta} &= \operatorname*{arg\,min}_{\boldsymbol\eta} D_\alpha(p_* \Vert q_{\boldsymbol\eta}) \, .
\end{align*}

For that purpose, we use stochastic gradient descent, which requires us to find an approximation to $\frac{\partial}{\partial {\boldsymbol{\eta}}} D_\alpha(p_* \Vert q_{\boldsymbol\eta})$.
In this work, we focus on the path gradient estimator because of its known superiority in the special cases of the reverse and forward KL divergences \citep{Roeder2017,Vaitl2022,Andrade2024b}.

We define the path gradient estimator by
\begin{align} \label{eq_renyi_path_gradient_estimator}
    \text{PathG}_\alpha := 
     - \sum_{k = 1}^n  \frac{w(\mathbf{z}_k)^{\alpha}}{\sum_{k' = 1}^n w(\mathbf{z}_{k'})^\alpha}  \Big( \frac{\partial}{\partial {\boldsymbol{\theta}}}   \log \frac{p(\boldsymbol{\theta}, D)}{q_{\boldsymbol{\eta}}(\boldsymbol{\theta})} \Big|_{\boldsymbol{\theta} = f_{\boldsymbol{\eta}}(\mathbf{z}_k)}  \Big)  \Big(\frac{\partial}{\partial {\boldsymbol{\eta}}} f_{\boldsymbol{\eta}}(\mathbf{z}_k) \Big)  \, ,
\end{align}
with independent samples $\mathbf{z}_k \sim q_0$ for $k = 1, \ldots, n$ and weights given by $w(\mathbf z) :=\frac{p(f_{\boldsymbol\eta}(\mathbf z),D)}{q_{\boldsymbol\eta}(f_{\boldsymbol\eta}(\mathbf z))}$.

The following proposition shows that this estimator is strongly consistent under the standard assumptions summarized in Appendix~\ref{app_assumptions}.

\begin{restatable}{proposition}{pathGradientConsistency}
\label{prop_path_grad}
Let $0 \leq \alpha \leq 1$ and suppose Assumptions~\ref{ass:renyi_densities}--\ref{ass:kl_endpoint_domination}
hold. 
Then, for i.i.d. samples $\mathbf z_k\sim q_0$,
\begin{align*}
    \text{PathG}_\alpha
    \xrightarrow[n\to\infty]{\mathrm{a.s.}}
    \frac{\partial}{\partial\boldsymbol\eta}
    D_\alpha(p_*\Vert q_{\boldsymbol\eta}).
\end{align*}
\end{restatable}

This proposition establishes that Equation~\eqref{eq_renyi_path_gradient_estimator} defines a path gradient estimator for a divergence.
In contrast, \citet{FinkeThiery2019} heuristically motivated Equation~\eqref{eq_renyi_path_gradient_estimator} as a way to minimize the variance of the forward KL gradient estimator.

There are two important special cases of $\text{PathG}_\alpha$. For $\alpha = 1$, we recover the path gradient for the forward KL \citep{Vaitl2022}. For $\alpha = 0$, $\text{PathG}_0$ equals the path gradient for the reverse KL \citep{Roeder2017}.

In the next section, we discuss the signal-to-noise ratio of $\text{PathG}_\alpha$ and how the choice of $\alpha$ can improve it.

\section{SNR Analysis} \label{sec_variance_analysis}

For stochastic optimization, we are interested in the error of a gradient estimator relative to the true gradient.
For a scalar random variable $g$ with $0<\mathbb E[g^2]<\infty$, we define the signal-to-noise ratio as follows.
\begin{align} \label{eq_snr_definition}
    \text{SNR}(g) := \frac{\mathbb{E}[g]^2}{\mathbb{E}[g^2]} \, .
\end{align}
Note that, since $0 \leq \V[g] = \mathbb{E}[g^2] - \mathbb{E}[g]^2$, we have that $0 \leq \text{SNR}(g) \leq 1$.
In particular, we are interested in $g := (\text{PathG}_\alpha)_i$, i.e., in analyzing $\text{SNR}((\text{PathG}_\alpha)_i)$ for any arbitrary dimension $i$ of the path gradient estimator $\text{PathG}_\alpha$.
We note that due to the self-normalization in Equation~\eqref{eq_renyi_path_gradient_estimator}, $\text{PathG}_\alpha$ is a biased estimator for $\alpha > 0$ and therefore $\mathbb{E}[(\text{PathG}_\alpha)_i] \neq \frac{\partial}{\partial \eta_i} D_\alpha(p_*\Vert q_{\boldsymbol\eta})$.\footnote{For special cases, the bias can be 0, even if $\alpha > 0$.}
As such, analyzing the mean squared error (MSE) between $\text{PathG}_\alpha$ and the true gradient $\frac{\partial}{\partial\boldsymbol\eta} D_\alpha(p_*\Vert q_{\boldsymbol\eta})$ might appear more reasonable. Nevertheless, both are equally informative, since here in this case we have that the $\text{relative MSE}$ equals $1 - \mathrm{SNR} + o(n^{-1})$, which we show in Appendix \ref{appendix_relationship_SNR_MSE}.

In order to analyze the SNR dependence on the model dimension $d$, we follow previous work \citep{Geffner2021,Neal2001} and assume that the joint distribution $p(\boldsymbol{\theta}, D)$ and the variational approximation $q_{\boldsymbol{\eta}}(\boldsymbol{\theta})$ factorize across dimensions, i.e.
\begin{align} \label{eq_independent_dim_assumption}
    w(\mathbf{z}) = \frac{p(\boldsymbol{\theta}, D)}{q_{\boldsymbol{\eta}}(\boldsymbol{\theta})} = \prod_{j=1}^d h_j(z_j) \, ,
\end{align}
where $\boldsymbol{\theta}=f_{\boldsymbol{\eta}}(\mathbf{z})$ and
$h_j(z_j)= \frac{p_j(f_{\boldsymbol{\eta}_j}(z_j),D)}{q_{\boldsymbol{\eta}_j}(f_{\boldsymbol{\eta}_j}(z_j))} > 0$,
with $p(\boldsymbol\theta,D)=\prod_{j=1}^d p_j(\theta_j,D)$.
Here $f_{\boldsymbol{\eta}_j}$ transforms $z_j$ to $\theta_j$, and
$\{\boldsymbol{\eta}_j\}_{j=1}^d$ is a partition of the variational parameters.
We also assume $q_0(\mathbf z)=\prod_{j=1}^d q_0(z_j)$, so the dimensions of the base distribution are independent and identically distributed.

Let $j\in\{1,\ldots,d\}$ index the parameter block $\boldsymbol{\eta}_j$ containing $\eta_i$.
To avoid clutter in the notation, in the following, we write $\text{PathG}_\alpha$ as shorthand for $(\text{PathG}_\alpha)_i$.
The numerator summand of $\text{PathG}_\alpha$ is then
\begin{align} \label{eq_s_h_usage}
    &w(\mathbf z)^\alpha
    \left(
    \frac{\partial}{\partial\boldsymbol\theta}
    \log\frac{p(\boldsymbol\theta,D)}{q_{\boldsymbol\eta}(\boldsymbol\theta)}
    \Big|_{\boldsymbol\theta=f_{\boldsymbol\eta}(\mathbf z)}
    \right)
    \frac{\partial f_{\boldsymbol\eta}(\mathbf z)}{\partial\eta_i}
    \nonumber\\
    &=w(\mathbf z)^{\alpha-1}s(z_j)
    \frac{\partial}{\partial\theta_j}
    \frac{p(\boldsymbol\theta,D)}{q_{\boldsymbol\eta}(\boldsymbol\theta)}
    \Big|_{\boldsymbol\theta=f_{\boldsymbol\eta}(\mathbf z)}
    \nonumber\\
    &=s(z_j)h_j(z_j)^{\alpha-1}
    \left(\frac{\partial}{\partial\theta_j}h_j(z_j)\right)
    \prod_{j'\neq j}h_{j'}(z_{j'})^\alpha \, ,
\end{align}
since the vector $\frac{\partial}{\partial\eta_i} f_{\boldsymbol\eta}(\mathbf z)$
is zero except at position $j$, where we denote the entry by $s(z_j)$.
Here $\frac{\partial}{\partial\theta_j}h_j(z_j)$ denotes the derivative of
$\frac{p_j(\theta_j,D)}{q_{\boldsymbol\eta_j}(\theta_j)}$ with respect to $\theta_j$,
evaluated at $\theta_j=f_{\boldsymbol\eta_j}(z_j)$ with $\boldsymbol\eta_j$ fixed.

In the following, we analyze the estimator as $n\to\infty$ for fixed $d$.
To obtain the same factor in each dimension, we assume additionally that
$h_j=h$ for all $j$.  Define the scalar numerator summand $v$ by
\begin{align}
    \tilde s_\alpha(z)
    &:=s(z)h(z)^{\alpha-1}\frac{\partial}{\partial\theta}h(z), \nonumber \\
    v(\mathbf z) &:=\tilde s_\alpha(z_j)\prod_{j'\neq j}h(z_{j'})^\alpha, \label{eq_def_v} \\
    \omega(\mathbf z)&:=w(\mathbf z)^\alpha \, , \label{eq_def_omega} 
\end{align}
where the reader should take note of the difference between the definitions of $\omega(\mathbf{z})$ (with $\alpha$ exponentiation) and $w(\mathbf z)$ (without $\alpha$ exponentiation).
For i.i.d. samples $\mathbf z_k\sim q_0$, let
$v_k := v(\mathbf z_k)$ and $\omega_k := \omega(\mathbf z_k)$, for $k=1,\ldots,n$.
Equation~\eqref{eq_renyi_path_gradient_estimator} then gives
\begin{align} \label{eq_high_dim_simplified_pathG}
    \text{PathG}_\alpha
    =-\frac{\sum_{k=1}^n v_k}{\sum_{k=1}^n \omega_k}.
\end{align}

With this preparation in place, we can state our main result: 
\begin{restatable}{proposition}{renyiPathSnr}
\label{thm:renyi_path_snr}
Assume the above factorization assumptions. Additionally, assume that 
\[
    \mathbb E[v^2]<\infty,\qquad
    \mathbb E[\omega^2]<\infty,\qquad
    \mathbb E[\omega^{-\delta}]<\infty
    \quad\text{for some }\delta>0,
\]
and $\mathbb E[v]\neq0$.
Then, for fixed $d$ and $0 \leq \alpha \leq 1$, as $n\to\infty$,
\begin{align*}
    \text{SNR}(\text{PathG}_\alpha)
    =1-\frac{1}{n}\kappa_\alpha u_\alpha^{d-1}+o(n^{-1}) \, ,
\end{align*}
where
\begin{align*}
    u_\alpha
    &:=\frac{\mathbb E[h(z)^{2\alpha}]}
             {\mathbb E[h(z)^\alpha]^2}\geq1,\\
    \kappa_\alpha
    &:=\mathbb E\!\left[
    \left(
    \frac{\tilde s_\alpha(z)}{\mathbb E[\tilde s_\alpha(z)]}
    -\frac{h(z)^\alpha}{\mathbb E[h(z)^\alpha]}
    \right)^2\right]\geq0 \, ,
\end{align*}
with all expectations taken with respect to $z\sim q_0$.
\end{restatable}

At the beginning of the training, apart from pathological cases, we have $\kappa_\alpha > 0$.
Furthermore, unless $\alpha = 0$, we have that $u_\alpha > 1$, and therefore Proposition \ref{thm:renyi_path_snr} shows that the signal-to-noise ratio degrades exponentially fast with the target distribution's dimension $d$. This means that, for $\alpha > 0$, special care is needed for ensuring stable gradient estimates for high-dimensional variational inference with the R\'enyi divergence.
Interestingly, the base of the exponential factor $u_\alpha$ can be expressed as the chi-square divergence between the posterior distribution tempered by $\alpha$ and the variational approximation $q$, as shown in the following lemma.

\begin{restatable}{lemma}{chiSquareAlpha} 
\label{cor_u_alpha_chi2}
Under the same assumptions as in Proposition~\ref{thm:renyi_path_snr}, define the probability density $p_\alpha$ for one dimension as 
\begin{align} \label{eq_p_alpha_definition}
p_\alpha(\theta)&\propto
   p(\theta | D)^\alpha q(\theta)^{1-\alpha} \, ,
\end{align}    
where $p(\theta | D)$ is the one-dimensional marginal posterior density, which is the same for all dimensions. 
Then we have
\begin{align}
    u_\alpha
      =1+\chi^2(p_\alpha\Vert q) \, ,
    \label{eq:u_alpha_chi2}
\end{align}
where $\chi^2$ denotes the chi-square divergence.
\end{restatable}

Proposition \ref{thm:renyi_path_snr} and Lemma \ref{cor_u_alpha_chi2} suggest that for decreasing $\alpha$, we should expect more stable gradient estimates.
We make this observation precise in the following corollary.

\begin{restatable}{corollary}{snrAlphaComparison}
\label{thm_snr_alpha_comparison}
Let $0 \leq \alpha_1 < \alpha_2 \leq 1$, and assume that the conditions of
Proposition~\ref{thm:renyi_path_snr} hold.
Assume further that $\text{SNR}(\text{PathG}_{\alpha_2})<1$ for
some $n\geq1$ and $d\geq1$. 
Then there exist a finite number of dimensions $d_0$ and a finite number of samples $n_0$ such that for all $d \geq d_0$ and $n \geq n_0$, we have
\begin{align*}
    \text{SNR}(\text{PathG}_{\alpha_1}) > \text{SNR}(\text{PathG}_{\alpha_2}) \, .
\end{align*}
\end{restatable}

From the above results, we expect that for high-dimensional target distributions, the R\'enyi divergence with a smaller $\alpha$ should be preferred with respect to SNR. 
However, unfortunately, a smaller $\alpha$ leads to an increased risk of mode collapse (see \citep{Minka2005} in connection with Remark \ref{rem_renyi_vs_alpha_divergence}).
Therefore, rather than reducing $\alpha$, we also consider annealing of the target distribution.

\subsection{SNR Stabilization via Annealing}

Let us assume $\alpha$ fixed, and instead consider a tempered target distribution
$p_*  \propto q^{1 - \beta}(\boldsymbol{\theta}) p(\boldsymbol{\theta}, D)^\beta$.
Again decreasing $\beta$ can improve the SNR, as shown in the following corollary:

\begin{corollary}[Annealing with fixed $\alpha$-divergence]
\label{cor_beta_annealing}
Consider a fixed $\alpha$, with $0<\alpha\leq1$.
Replace the target distribution $p(\theta | D)$ by the annealed distribution $p(\theta | D)^\beta q(\theta)^{1-\beta}$.
Denote the path gradient estimator with this annealed distribution as the target by $\text{PathG}^{(\beta)}_\alpha$.
Assume the assumptions of Proposition~\ref{thm:renyi_path_snr} and $\text{SNR}(\text{PathG}_{\alpha})<1$, for
some $n\geq1$ and $d\geq1$. Let $0<\beta_1<\beta_2\leq1$.
Then there exist a finite number of dimensions $d_0$ and a finite number of samples $n_0$ such that for all $d \geq d_0$ and $n \geq n_0$, we have
\begin{align*}
    \text{SNR}(\text{PathG}^{(\beta_1)}_\alpha)
    > \text{SNR}(\text{PathG}^{(\beta_2)}_\alpha) \, .
\end{align*}
\end{corollary}

\begin{proof}
By replacing $p(\theta | D)$ with $p(\theta | D)^\beta q(\theta)^{1-\beta}$ and using the original definition of $p_\alpha$ from Equation \eqref{eq_p_alpha_definition}, we see that $p_\alpha$ changes to $p_{\beta \alpha}$, as follows.
\begin{align*}
   (p(\theta | D)^\beta q(\theta)^{1-\beta})^\alpha q(\theta)^{1-\alpha} &= p(\theta | D)^{\alpha \beta} q(\theta)^{\alpha-\beta \alpha} q(\theta)^{1-\alpha} \\
   &= p(\theta | D)^{\alpha \beta} q(\theta)^{1-\beta \alpha} \\
    &= p_{\beta \alpha}
 \end{align*}
Since $\beta_1 \alpha < \beta_2 \alpha$, using Lemma \ref{lem_alpha_chi2} and the same argument as in Corollary \ref{thm_snr_alpha_comparison} proves the result.
\end{proof}

From our results and discussion so far, it is clear that, if the computational costs allow, then the ideal algorithm would be to fix $\alpha := 1$, and proceed with the following steps:
\begin{enumerate}
\item Initially set $\beta$ to a small positive value close to 0 such that the SNR is above a certain threshold $\tau$.
\item Train $q_{\boldsymbol{\eta}}$ using as the target distribution $q^{1 - \beta}(\boldsymbol{\theta}) p(\boldsymbol{\theta}, D)^\beta$.
\item Increase $\beta$ by some value $\delta$, subject to $\text{SNR}$ staying above $\tau$, and continue with step 2, until we reach $\beta = 1$.
\end{enumerate}
Indeed, a very similar algorithm to the above was recently proposed by \citet{Wang2025AdaptiveAnnealing} with the difference that the threshold in SNR is replaced by a threshold on the effective sample size (ESS).
The disadvantage of the above annealing scheme, which adaptively increases $\beta$, is that no guarantees on the training runtime can be made.
In particular, for a limited training budget, we might end up reaching only an annealed target distribution with $\beta \ll 1$.

\section{$\alpha$-Adaptive Annealing} \label{sec_alpha_adaptive_annealing}

Since a $\beta$-adaptive annealing scheme, as in \citet{Wang2025AdaptiveAnnealing}, is unsuitable for a fixed training budget, we propose a fixed $\beta$ annealing scheme with an adaptive choice of $\alpha$. The resulting $\alpha$-adaptive annealing algorithm, shown in Algorithm~\ref{alg_annealedRenyiDiv_with_path_gradients}, is guaranteed to reach $\beta = 1$ for the pre-defined training budget $t_{max}$.

In Algorithm~\ref{alg_annealedRenyiDiv_with_path_gradients}, we use a geometric annealing scheme, where $\beta$ is increased every $t_{int}$ iterations (line 14). We define
\begin{align*}
\text{geometric}(\beta_0, i, m) := \beta_0^{1 - (i / m) } \, .
\end{align*}
Note that the first $t_{int}$ iterations use $\beta_0$, and the last $t_{int}$ iterations use $\beta=1$.

Moreover, Algorithm~\ref{alg_annealedRenyiDiv_with_path_gradients} uses the relative effective sample size $\frac{\text{ESS}(\alpha, \beta)}{n}$ to decide the initial choice of the temperature (line 4) and the choice of $\alpha$ (line 15) at a pre-defined interval $t_{int}$.
Given samples $\boldsymbol{\theta}_k \sim q_{\boldsymbol{\eta}}$, we define the effective sample size 
\begin{align*}
    \text{ESS}(\alpha, \beta) :=
    \frac{
        \left(\sum_{k=1}^n w_k(\beta)^\alpha \right)^2
    }{
        \sum_{k=1}^n w_k(\beta)^{2\alpha}
    } \, ,
\end{align*}
where 
\begin{align*}
w_k(\beta) :=   \frac{
        q_0(\boldsymbol{\theta}_k)^{1-\beta}p(\boldsymbol{\theta}_k,D)^\beta
 }{q_{\boldsymbol{\eta}}(\boldsymbol{\theta}_k)} \, .
\end{align*}

We choose $\alpha$ using ESS, instead of SNR, for two reasons:
(1) evaluating the SNR for each dimension of the path gradient is computationally expensive, and (2) estimating the SNR when $q_{\boldsymbol{\eta}}$ is close to the target distribution is numerically unstable. To understand the latter, observe that if $\chi^2(p_*\Vert q_{\boldsymbol{\eta}})\to0$, then $\mathbb{E}[\text{PathG}_{\alpha}]$ and $\mathbb{V}[\text{PathG}_{\alpha}]$ approach 0, which makes the SNR, as given by Equation~\eqref{eq_snr_definition}, ill-defined.

\begin{algorithm}
	\caption{Annealed $\alpha$-Adaptive R\'enyi Divergence}\label{alg_annealedRenyiDiv_with_path_gradients} 
\KwInput{$p(\boldsymbol{\theta}, D), q_0(\boldsymbol{\theta}), \tau, t_{int}, t_{max}$}
\KwOutput{variational approximation $q_{\boldsymbol{\eta}}$} 
$t  := 0$  \\ 
$\alpha := 1 $ \\
initialize $\boldsymbol{\eta}$ such that $q_{\boldsymbol{\eta}} = q_0$. \\
$\beta_0 := \max_\beta \{ 0 < \beta \leq 1 \, | \, \frac{\text{ESS}(\alpha, \beta)}{n} \geq \tau  \}  $ \\
$\beta := \beta_0$ \\
initialize optimizer $\mathcal{O}$ \\ 
\Repeat{$(t \geq  t_{max})$} { 
$p_*  :\propto q_0^{1 - \beta}(\boldsymbol{\theta}) p(\boldsymbol{\theta}, D)^\beta$ \\
\tcp{update $\boldsymbol{\eta}$}
estimate $\frac{\partial}{\partial {\boldsymbol{\eta}}} D_\alpha(p_* \Vert q_{\boldsymbol\eta})$ using $\text{PathG}_\alpha$ from Equation \eqref{eq_renyi_path_gradient_estimator} \\ find step size $\xi$ and direction $\Delta \boldsymbol{\eta}(\frac{\partial}{\partial {\boldsymbol{\eta}}} D_\alpha(p_* \Vert q_{\boldsymbol\eta}) ))$ with $\mathcal{O}$. \\
$\boldsymbol{\eta} := \boldsymbol{\eta} + \xi \Delta \boldsymbol{\eta} $  \\
$t  := t + 1$ \\
\tcp{increase temperature every $t_{int}$ iterations}
	\If{\scalebox{0.92}{$t \bmod t_{int} = 0$}}{
					$\beta := \text{geometric}(\beta_0, \floor{t / t_{int}}, \floor{(t_{max}  - 1) / t_{int}})$   \\
				$\alpha := \max_\alpha \{ 0 \leq \alpha \leq 1 \, | \, \frac{\text{ESS}(\alpha, \beta)}{n} \geq \tau  \}  $ \\
				reset history of optimizer $\mathcal{O}$. 
			}
}
\end{algorithm}

Note that as $t_{max}$ increases, the increase of $\beta$ at each interval (line 14 of Algorithm \ref{alg_annealedRenyiDiv_with_path_gradients}) approaches 0, and as a consequence $\frac{\text{ESS}(\alpha, \beta)}{n}$ approaches 1. Therefore, for larger $t_{max}$, the selected $\alpha$ in line 15 will become close to 1.
In summary, this means that if the computational budget is large enough, then Algorithm \ref{alg_annealedRenyiDiv_with_path_gradients} will behave just like forward KL training with geometric annealing. On the other hand, for smaller computational budgets, $\alpha$ will be reduced to ensure stable estimates of the gradients (see Corollary \ref{thm_snr_alpha_comparison}), which we expect to improve training.

\section{Experiments} \label{sec_experiments}

For all experiments, we use as the variational approximation family Real NVPs \citep{Dinh2016} with 16 layers where each layer uses a neural network with a 40-dimensional hidden layer.
 The number of Monte Carlo samples $n$ is set to $256$.
We use Adam \citep{kingma2015adam} as the optimizer, with a learning rate of $10^{-3}$ for the reverse KL (RKL) and $10^{-4}$ for the forward KL (FKL)  and adaptive R\'enyi divergence (Ada-R\'enyi).
For the initial flow distribution we use $q_0 := \mathcal{N}(0, \sigma^2_0)$, with $\sigma^2_0 = 10$.
For all annealed methods we set $t_{int} = 1000$ and $\tau := 0.1$ and use the initial $\beta$ as defined in line 4 of Algorithm \ref{alg_annealedRenyiDiv_with_path_gradients}.
In the main comparison, all methods (with and without annealing) use the same total number of iterations $t_{\max}=200{,}000$.
For each target, we compare Ada-R\'enyi, RKL, and FKL with and without annealing. Without annealing, $\beta$ is fixed to 1, and Ada-R\'enyi updates $\alpha$ every $1000$ iterations.

For each trained normalizing flow, we estimate the log normalization constant via importance sampling, using $20$ independent repetitions of $20{,}000$ samples each. We repeat training with 3 seeds and show the result of all $3 \times 20$ estimates.

As a reference, we compare to adaptive tempered sequential Monte Carlo (SMC) \citep{DelMoralDoucetJasra2006} as implemented in BlackJAX \citep{CabezasEtAl2024BlackJAX}. In the following figures, each diamond shows the estimate from one of four independent SMC runs (Appendix~\ref{app_smc}).
We did not compare to FAB \citep{Midgley2022} due to the long training time.\footnote{More than 20 hours for the ``Many Well'' distribution with $d=32$ dimensions.}

Concerning the runtime of each method, we note that the training time of all normalizing flow methods is similar, whereas SMC's sampling time is sometimes considerably shorter. However, normalizing flow methods require a smaller number of gradient evaluations than SMC (see Table~\ref{tab_gradient_evaluations}),
and for the Bayesian neural network model (Section \ref{subsec_exp_BNN}), they are considerably faster  (see Appendix \ref{tab_experiment_runtimes} for details).

\subsection{Many Well}

\begin{figure}[!htbp]
    \centering
    \includegraphics[width=\linewidth]{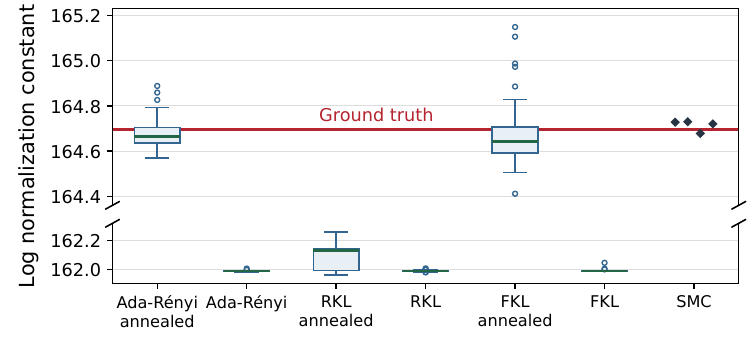}
    \caption{Log normalization constant estimates for Many Well ($d=1000$, $16$ double-well factors). The red line marks the ground truth.}
    \label{fig:logml_many_well}
\end{figure}

As our first experiment, we extend the ``Many Well'' distribution of \citet{Midgley2022} to $d=1000$ dimensions.
The target density $p_*$ is the product of a standard Gaussian on the first $968$ coordinates and $16$ independent two-dimensional double-well factors on the remaining $32$ coordinates. Each double-well factor has two modes, so $p_*$ has $2^{16}$ modes. Since the Gaussian density integrates to one, $p_*$ has the same normalization constant as the original $32$-dimensional target.
Figure~\ref{fig:logml_many_well} shows the log normalization constant estimates of all methods. Among all variational inference methods, the proposed method Ada-R\'enyi annealed (Algorithm \ref{alg_annealedRenyiDiv_with_path_gradients}) is closest to the ground truth, whereas FKL annealed is the second-best method.

\begin{figure}[!htbp]
    \centering
    \includegraphics[width=\linewidth]{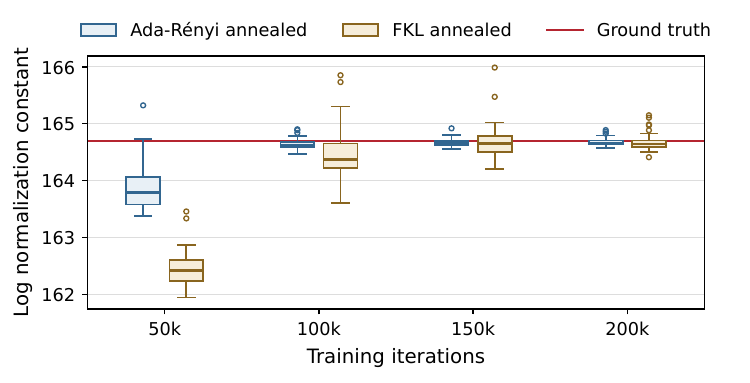}
    \caption{Log normalization constant estimates for Many Well at training iterations $t_{max} \in \{50k, 100k, 150k, 200k\}$.
    }
    \label{fig:logml_many_well_training_iterations}
\end{figure}

\begin{figure}[!htbp]
    \centering
    \includegraphics[width=\linewidth]{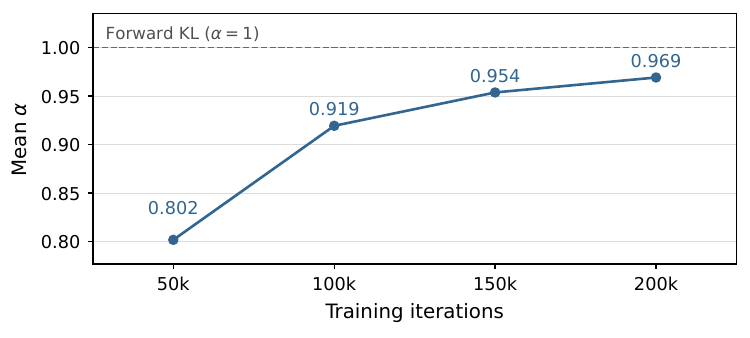}
    \caption{
    Ada-R\'enyi annealed's $\alpha$ value that was selected by Algorithm \ref{alg_annealedRenyiDiv_with_path_gradients} on average (over all iterations) for $t_{max} \in \{50k, 100k, 150k, 200k\}$ on Many Well.
      }
    \label{fig:many_well_mean_alpha}
\end{figure}

In Figure~\ref{fig:logml_many_well_training_iterations}, we compare Ada-R\'enyi and FKL annealed for different computational budgets, where we vary $t_{\max}$ between $50{,}000$ and $200{,}000$. We see that for a smaller number of training iterations, Ada-R\'enyi is considerably closer to the ground truth than FKL.
Figure~\ref{fig:many_well_mean_alpha} confirms that this is due to an $\alpha$ value that is getting smaller for more restricted computational budgets. (See also discussion at the end of Section \ref{sec_alpha_adaptive_annealing} and Corollary \ref{thm_snr_alpha_comparison}.)

\FloatBarrier

\subsection{Bayesian Frequency Estimation}

We consider a high-dimensional non-conjugate Bayesian regression model for estimating the frequency of a periodic signal, which is similar to the ones used in astronomy \citep{Mortier2015,Olspert2018,Feng2017}.
In detail, the response is modeled by 
\begin{align*}
    y_i = a\cos(2\pi f t_i) + b\sin(2\pi f t_i)
        + c + h\tilde t_i + \sum_{j=1}^{m} x_{ij}\gamma_j + \varepsilon_i,
    \qquad \varepsilon_i \overset{\mathrm{iid}}{\sim} \mathcal{N}(0,0.3^2) \, ,
\end{align*}
where $\tilde t_i$ denotes the standardized times, i.e. the observed times $t_i$ centered and scaled to unit variance.
The parameters of this model are $(f, a, b, c, h) \in \mathbb{R}^5$ and $(\gamma_1,\ldots,\gamma_m) \in \mathbb{R}^m$. 
For all parameters we assume a Gaussian prior with mean 0 and variance 4, except for the frequency parameter $f$, whose prior we set to $\mathrm{Uniform}(0.05,2)$.
Given the observed data $D := \{(y_i, t_i, \mathbf{x}_i)\}_{i = 1}^n$, our goal is to estimate the marginal likelihood
$p(\mathbf{y} | \mathbf{t}, \mathbf{X})$.

Note that conditional on $f$, the above model is a standard conjugate Bayesian regression model. Therefore, for evaluation, we can estimate the marginal likelihood with high accuracy as follows. First, for fixed $f$, we integrate out the linear coefficients analytically, and then, second, we integrate over $f$ by one-dimensional quadrature.

\begin{figure}[!htbp]
    \centering
    \includegraphics[width=\linewidth]{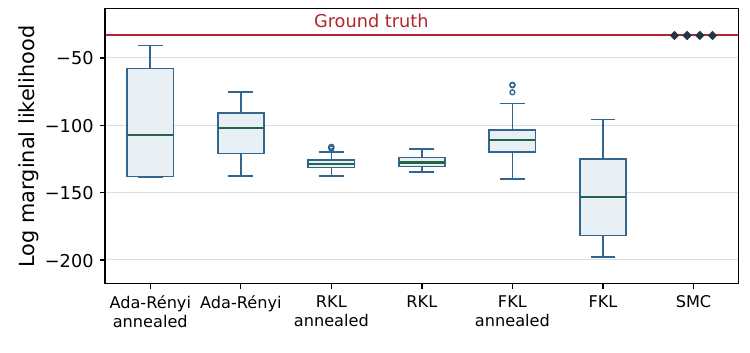}
    \caption{Log marginal likelihood estimates for Bayesian frequency estimation with $d=1000$. The red line marks the quadrature reference.}
    \label{fig:logml_bayesian_frequency_estimation}
\end{figure}

For our experiments, we take $m = 995$ and $n = 60$, where the observed data is generated such that there are approximately four modes in the posterior (see Appendix \ref{app_data_gerantion_BFE} for details). Therefore, the total number of parameters $d$ is 1000.
Figure~\ref{fig:logml_bayesian_frequency_estimation} compares the estimates with the quadrature reference.

\begin{figure}[!htbp]
    \centering
    \includegraphics[width=\linewidth]{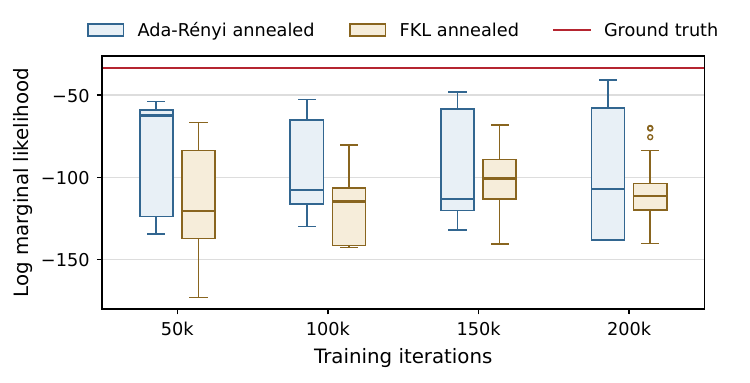}
    \caption{Log marginal likelihood estimates for Bayesian frequency estimation at training iterations $t_{max} \in \{50k, 100k, 150k, 200k\}$.}
    \label{fig:logml_bayesian_frequency_estimation_training_iterations}
\end{figure}

Next, we analyze the performance for different numbers of training iterations.
Figure~\ref{fig:logml_bayesian_frequency_estimation_training_iterations} compares annealed Ada-R\'enyi and FKL across four training budgets. 
Except for $t_{max} = 150{,}000$,  Ada-R\'enyi annealed is closer to the ground truth than FKL annealed. 

\FloatBarrier

\subsection{Bayesian Neural Network Regression} \label{subsec_exp_BNN}

\begin{figure}[!htbp]
    \centering
    \includegraphics[width=\linewidth]{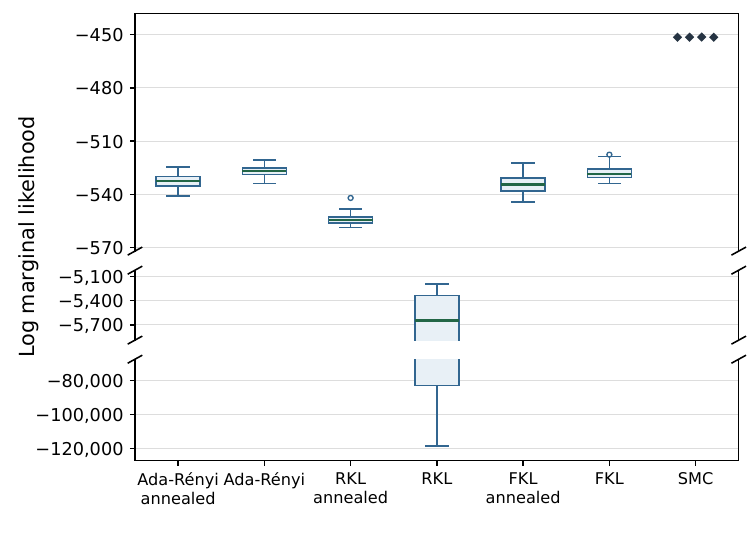}
    \caption{Log marginal likelihood estimates for Bayesian neural network regression on the yacht data with $d=2951$.
    Compared to SMC, all variational methods seem to underestimate the log marginal likelihood.}
    \label{fig:logml_bayesian_neural_network}
\end{figure}

We consider a Bayesian neural network for non-linear regression. 
For an input $\mathbf{x}_i \in \mathbb{R}^{h_0}$, the two hidden layers of width $h$ and the response are given by
\begin{align*}
    \mathbf{h}_{i,1} &= \phi(W_1^\top \mathbf{x}_i + \mathbf{b}_1) \, , \qquad
    \mathbf{h}_{i,2} = \phi(W_2^\top \mathbf{h}_{i,1} + \mathbf{b}_2) \, , \\
    y_i &= \mathbf{w}^\top \mathbf{h}_{i,2} + b + \varepsilon_i \, , \qquad
    \varepsilon_i \overset{\mathrm{iid}}{\sim} \mathcal{N}(0,1) \, ,
\end{align*}
where the SiLU activation function $\phi(t) = t/(1+e^{-t})$ is applied element-wise.
For the  weights $W_1 \in \mathbb{R}^{h_0 \times h}, W_2 \in \mathbb{R}^{h \times h}, \mathbf{w} \in \mathbb{R}^h$ and biases $\mathbf{b}_1,\mathbf{b}_2 \in \mathbb{R}^h, b \in \mathbb{R}$, we assume independent standard Gaussian priors.
Given the observed data $D := \{(y_i,\mathbf{x}_i)\}_{i=1}^n$, our goal is to estimate the marginal likelihood $p(\mathbf{y} \mid \mathbf{X})$.
For our experiments, we use the yacht data set \citep{Gerritsma1981} with $n=308$ observations and $h_0 = 6$ covariates.\footnote{We standardize each of the six covariates and the response to have mean zero and unit variance.}
We take $h=50$ units in each hidden layer, giving in total $d=2951$ parameters.
Note that the posterior is multi-modal due to permutation invariances of the hidden layer weights (see e.g. \citep{Bishop2023}).
Figure~\ref{fig:logml_bayesian_neural_network} compares the log marginal likelihood estimates on the yacht data.
No ground truth is available for the marginal likelihood, but compared to SMC, all variational methods seem to underestimate the marginal likelihood.
This is also suggested by our next experiments, which show that increasing the number of training iterations $t_{max}$ tends to lead to higher marginal likelihood estimates.

\begin{figure}[!htbp]
    \centering
    \includegraphics[width=\linewidth]{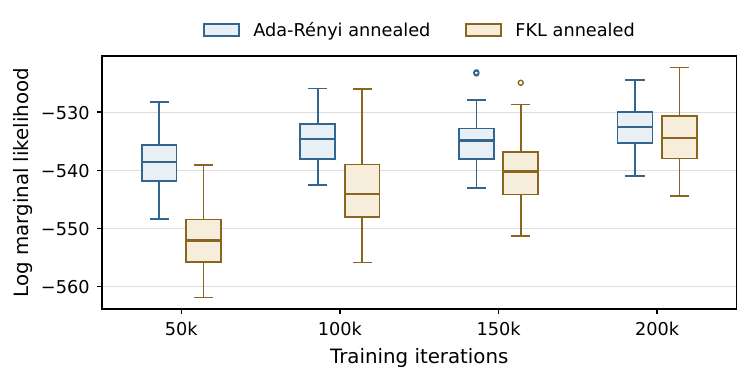}
    \caption{Log marginal likelihood estimates for Bayesian neural network regression on the yacht data at training iterations $t_{max} \in \{50k, 100k, 150k, 200k\}$.}
    \label{fig:logml_bayesian_neural_network_training_iterations}
\end{figure}

In Figure~\ref{fig:logml_bayesian_neural_network_training_iterations}, we compare annealed Ada-R\'enyi and FKL for different training iterations $t_{max}$.
We observe that, in particular for smaller training budgets, Ada-R\'enyi provides considerably higher log marginal likelihood estimates.

\FloatBarrier

\subsection{Sparse Bayesian Logistic Regression}

Finally, we consider a sparse Bayesian logistic regression model for classifying ovarian tissue samples from gene expressions.
Given the covariates $\mathbf{x}_i \in \mathbb{R}^m$, intercept $\beta_0$, and regression coefficients $\boldsymbol{\beta} \in \mathbb{R}^m$, the binary responses are
\begin{align*}
    y_i \mid \pi_i &\sim \mathrm{Bernoulli}(\pi_i) \, , \qquad
    \log\frac{\pi_i}{1-\pi_i} = \beta_0 + \mathbf{x}_i^\top \boldsymbol{\beta} \, .
\end{align*}
For the regression coefficients we use the regularized horseshoe prior of \citet{PiironenVehtari2017} with the hyperparameters of the posteriorDB ovarian benchmark \citep{MagnussonEtAl2025}.
This model uses the non-centered parameterization, where each coefficient is given by
\begin{align*}
    \beta_j &= z_j \frac{c\,\tau\lambda_j}{\sqrt{c^2+\tau^2\lambda_j^2}} \, , \quad
    j=1,\ldots,m \, ,
\end{align*}
with $z_j \sim \mathcal{N}(0,1)$, and the local scales $\lambda_j$ and the global scale $\tau$ have half-Cauchy priors with scales $1$ and around $8.9 \times 10^{-4}$, respectively.
The slab width is $c=2\sqrt{u}$, where $u$ has an inverse-gamma prior with shape and scale both equal to $50$.
For the intercept $\beta_0$ the model assumes $\beta_0 \sim \mathcal{N}(0,5^2)$.
All components of $(\mathbf{z},\boldsymbol{\lambda},\tau,u,\beta_0)$ are independent a priori.
Given the observed data $D := \{(y_i,\mathbf{x}_i)\}_{i=1}^n$, our goal is to estimate the marginal likelihood $p(\mathbf{y} \mid \mathbf{X})$.

\begin{figure}[!htbp]
    \centering
    \includegraphics[width=\linewidth]{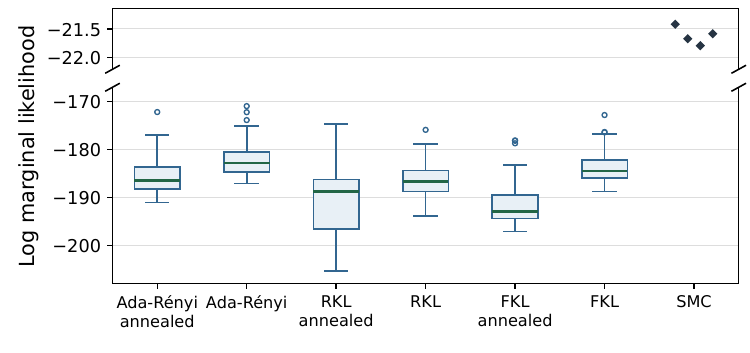}
    \caption{Log marginal likelihood estimates for sparse Bayesian logistic regression on the ovarian data ($d=3075$). 
    Compared to SMC, all variational methods seem to underestimate the log marginal likelihood.}
    \label{fig:logml_sparse_bayesian_logistic_regression}
\end{figure}

The ovarian dataset has $n=54$ observations and $m=1536$ covariates, resulting in a total of $d = 3075$ parameters.
This model and dataset were also analyzed by \citet{Zhang2022}, who report four modes in the posterior.
Figure~\ref{fig:logml_sparse_bayesian_logistic_regression} shows the log marginal likelihood estimates. 
As in Section \ref{subsec_exp_BNN}, no ground truth is available for the marginal likelihood, but compared to SMC, all variational methods seem to underestimate the marginal likelihood.

\begin{figure}[!htbp]
    \centering
    \includegraphics[width=\linewidth]{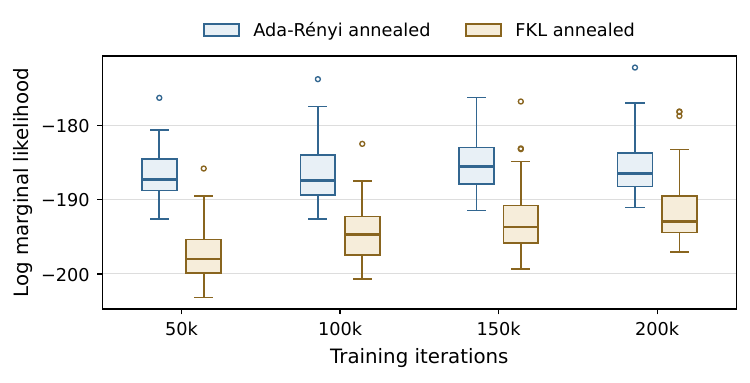}
    \caption{Log marginal likelihood estimates for sparse Bayesian logistic regression on the ovarian data at training iterations $t_{max} \in \{50k, 100k, 150k, 200k\}$.}
     \label{fig:logml_sparse_bayesian_logistic_regression_training_iterations}
\end{figure}

In Figure~\ref{fig:logml_sparse_bayesian_logistic_regression_training_iterations}, 
we compare annealed Ada-R\'enyi and FKL for different $t_{max}$. Again, we observe that Ada-R\'enyi provides considerably higher marginal likelihood estimates.

\FloatBarrier

\section{Related Work} \label{sec_related_works}
The R\'enyi divergence for variational inference was first proposed by \citet{Li2016}.
The path gradient estimator for the $\alpha$-scaled R\'enyi divergence, to the best of our knowledge, has not been explicitly proposed and analyzed previously.
\citet{FinkeThiery2019} consider the forward KL path gradient estimator, a special case of our proposed method, and suggest, as a heuristic,  exponentiating the importance weights by $\alpha$ to reduce the gradient's variance.\footnote{See Equation (14) and  Appendix A.3 of \citet{FinkeThiery2019}.} Interestingly, this proves to be equivalent to our proposed path gradient estimator for the $\alpha$-scaled R\'enyi divergence, providing theoretical justification for their heuristic.

Our analysis of the model dimension dependency is inspired by the works of \citet{Neal2001} and \citet{Geffner2021}, though their analysis is limited to importance sampling and the $\alpha$-divergence, and not the R\'enyi divergence.
We note that the importance weights of the R\'enyi divergence's path gradient estimator are the same as in importance sampling.
\citet{Agapiou2017} and \citet{Chatterjee2018} analyze importance sampling and its dependency on model dimension. However, their results are not directly applicable to our setting. In particular, the dimension-specific analysis in Section 2.4.1 of \citet{Agapiou2017} does not apply to our setting since the gradient of the R\'enyi divergence is \emph{not} in the product form that they require.

\citet{Daudel2023} and \citet{DaudelRoueff2026v2} study VR-IWAE bounds, which generalize the importance-weighted autoencoder (IWAE) bound \citep{Burda2015} and converge, under suitable conditions, to the variational R\'enyi (VR) bound \citep{Li2016} as the number of importance samples increases.
In Appendix~\ref{app:vr_iwae_mse}, we discuss the relation of our path gradient estimator to the VR-IWAE bound and show that our estimator has a lower mean squared error than the VR-IWAE bound for $\alpha$ sufficiently close to~$1$.
Our high-dimensional analysis builds on the general asymptotic expansions for ratios of sample means established by \citet{DaudelRoueff2026v2}.

An important special case of the R\'enyi divergence is the forward KL, which has recently gained in popularity for use in variational inference due to its mode-covering behavior \citep{Wahl2025,Schopmans2025,Wang2025AdaptiveAnnealing},
though these works consider mostly low-dimensional target distributions.
Path gradients for the forward KL were also proposed and analyzed by \citet{Vaitl2022}. However, they did not analyze the dependence of the estimator's SNR on the model dimension.
 Other approaches to forward KL minimization are  expectation propagation \citep{Minka2001,So2024} and Markovian score climbing \citep{Naesseth2020}, but the former is not applicable to normalizing flows and the latter requires MCMC sampling.
 
\section{Conclusion} \label{sec_conclusions}
We analyzed theoretically the performance of the path gradient estimator of a scaled version of the R\'enyi divergence which encompasses the reverse KL divergence ($\alpha = 0.0$) and the forward KL divergence ($\alpha = 1.0$) as special cases. Importantly, we showed that for $\alpha > 0$, the path gradient's signal-to-noise ratio degrades exponentially fast (Proposition~\ref{thm:renyi_path_snr}), where the degradation is higher for larger $\alpha$ (Corollary~\ref{thm_snr_alpha_comparison}). Motivated by the latter observation, we proposed an algorithm that adaptively chooses $\alpha$ based on the noise of the gradient estimate, combined with an annealing scheme with a fixed pre-defined number of iterations (Algorithm~\ref{alg_annealedRenyiDiv_with_path_gradients}).
Notably, our algorithm guarantees that training stops in the pre-defined number of iterations.
Our experiments on a synthetic target distribution and three Bayesian models with multi-modal high-dimensional posteriors show that the adaptive choice of $\alpha$ can lead to more accurate estimates of the marginal likelihood than those obtained with the forward KL divergence.

\section*{Funding}
This work was supported by JSPS KAKENHI Grant Number JP22K11934.

\section*{Acknowledgement}
We are grateful to Kamélia Daudel and all other participants at the ISBA World Meeting 2026 for discussions that helped us improve our preliminary work on the high-dimensional SNR analysis of the forward KL-divergence. 

\section*{AI Use Statement}
The author used generative AI to assist with coding, drafting proofs, simplifying mathematical derivations, and identifying relevant literature. The author manually checked all AI-assisted proofs and modified them to improve ease of understanding and readability. 
The author made the final decisions regarding the methodology, mathematical arguments, and interpretation of the results, and takes full responsibility for the accuracy and originality of the entire work.

\clearpage

\bibliographystyle{plainnat}
\bibliography{all_papers_bibliography_extended,renyi_refs}

@Article{jerfel2021variational,
  author        = {Jerfel, Ghassen and Wang, Serena and Fannjiang, Clara and Heller, Katherine A and Ma, Yian and Jordan, Michael I},
  journal       = {Uncertainty in Artificial Intelligence},
  title         = {Variational Refinement for Importance Sampling Using the Forward Kullback-Leibler Divergence},
  year          = {2021},
}

@book{boyd2004convex,
	author = {Boyd, Stephen and Vandenberghe, Lieven},
	publisher = {Cambridge university press},
	title = {Convex optimization},
	year = {2004}}

@inproceedings{kingma2015adam,
	author = {Kingma, Diederik P and Ba, Jimmy},
	booktitle = {ICLR},
	title = {Adam: A Method for Stochastic Optimization},
	year = {2015}}

@Article{Vaitl2022,
  author    = {Vaitl, Lorenz and Nicoli, Kim A and Nakajima, Shinichi and Kessel, Pan},
  journal   = {Machine Learning: Science and Technology},
  title     = {Gradients should stay on path: better estimators of the reverse-and forward KL divergence for normalizing flows},
  year      = {2022},
  number    = {4},
  pages     = {045006},
  volume    = {3},
  publisher = {IOP Publishing},
}

@Article{Dinh2016,
  author  = {Dinh, Laurent and Sohl-Dickstein, Jascha and Bengio, Samy},
  journal = {arXiv preprint arXiv:1605.08803},
  title   = {Density estimation using real nvp},
  year    = {2016},
}

@Article{Stimper2023,
  author  = {Vincent Stimper and David Liu and Andrew Campbell and Vincent Berenz and Lukas Ryll and Bernhard Sch{\"o}lkopf and Jos{\'e} Miguel Hern{\'a}ndez-Lobato},
  journal = {arXiv preprint arXiv:2302.12014},
  title   = {normflows: {A} {P}y{T}orch {P}ackage for {N}ormalizing {F}lows},
  year    = {2023},
}

@Article{Roeder2017,
  author  = {Roeder, Geoffrey and Wu, Yuhuai and Duvenaud, David K},
  journal = {Advances in Neural Information Processing Systems},
  title   = {Sticking the landing: Simple, lower-variance gradient estimators for variational inference},
  year    = {2017},
  volume  = {30},
}

@Article{Blei2017,
  author    = {Blei, David M and Kucukelbir, Alp and McAuliffe, Jon D},
  journal   = {Journal of the American statistical Association},
  title     = {Variational inference: A review for statisticians},
  year      = {2017},
  number    = {518},
  pages     = {859--877},
  volume    = {112},
  publisher = {Taylor \& Francis},
}

@Article{Zhang2018,
  author    = {Zhang, Cheng and B{\"u}tepage, Judith and Kjellstr{\"o}m, Hedvig and Mandt, Stephan},
  journal   = {IEEE transactions on pattern analysis and machine intelligence},
  title     = {Advances in variational inference},
  year      = {2018},
  number    = {8},
  pages     = {2008--2026},
  volume    = {41},
  publisher = {IEEE},
}

@InProceedings{Koehler2021,
  author       = {Koehler, Frederic and Mehta, Viraj and Risteski, Andrej},
  booktitle    = {International Conference on Machine Learning},
  title        = {Representational aspects of depth and conditioning in normalizing flows},
  year         = {2021},
  organization = {PMLR},
  pages        = {5628--5636},
}

@Article{Neal2001,
  author    = {Neal, Radford M},
  journal   = {Statistics and computing},
  title     = {Annealed importance sampling},
  year      = {2001},
  pages     = {125--139},
  volume    = {11},
  publisher = {Springer},
}

@Article{Kass1995,
  author    = {Kass, Robert E and Raftery, Adrian E},
  journal   = {Journal of the american statistical association},
  title     = {Bayes factors},
  year      = {1995},
  number    = {430},
  pages     = {773--795},
  volume    = {90},
  publisher = {Taylor \& Francis},
}

@Book{Bishop2023,
  author    = {Bishop, Christopher M and Bishop, Hugh},
  publisher = {Springer Nature},
  title     = {Deep learning: Foundations and concepts},
  year      = {2023},
}

@Article{Midgley2022,
  author  = {Midgley, Laurence Illing and Stimper, Vincent and Simm, Gregor NC and Sch{\"o}lkopf, Bernhard and Hern{\'a}ndez-Lobato, Jos{\'e} Miguel},
  journal = {arXiv preprint arXiv:2208.01893},
  title   = {Flow annealed importance sampling bootstrap},
  year    = {2022},
}

@InProceedings{Schopmans2025,
  author    = {Schopmans, Henrik and Friederich, Pascal},
  booktitle = {International Conference on Machine Learning},
  title     = {Temperature-Annealed Boltzmann Generators},
  year      = {2025},
}

@InProceedings{Wahl2025,
  author       = {Wahl, Stefan and Rousselot, Armand and Draxler, Felix and Koethe, Ullrich},
  booktitle    = {International Conference on Artificial Intelligence and Statistics},
  title        = {TRADE: Transfer of Distributions between External Conditions with Normalizing Flows},
  year         = {2025},
  organization = {PMLR},
  pages        = {3196--3204},
}

@InProceedings{Geffner2021,
  author       = {Geffner, Tomas and Domke, Justin},
  booktitle    = {International Conference on Machine Learning},
  title        = {On the difficulty of unbiased alpha divergence minimization},
  year         = {2021},
  organization = {PMLR},
  pages        = {3650--3659},
}

@Article{Minka2001,
  author  = {Minka, Thomas P},
  journal = {Proceedings of the Conference on Uncertainty in Artificial Intelligence},
  title   = {Expectation propagation for approximate Bayesian inference},
  year    = {2001},
}

@Article{Naesseth2020,
  author  = {Naesseth, Christian and Lindsten, Fredrik and Blei, David},
  journal = {Advances in Neural Information Processing Systems},
  title   = {Markovian score climbing: Variational inference with KL (p|| q)},
  year    = {2020},
  pages   = {15499--15510},
  volume  = {33},
}

@Article{So2024,
  author  = {So, Jonathan and Turner, Richard},
  journal = {Advances in Neural Information Processing Systems},
  title   = {Fearless stochasticity in expectation propagation},
  year    = {2024},
  pages   = {119742--119777},
  volume  = {37},
}

@Article{Agapiou2017,
  author    = {Agapiou, Sergios and Papaspiliopoulos, Omiros and Sanz-Alonso, Daniel and Stuart, Andrew M},
  journal   = {Statistical Science},
  title     = {Importance sampling: Intrinsic dimension and computational cost},
  year      = {2017},
  pages     = {405--431},
  publisher = {JSTOR},
}

@Article{Chatterjee2018,
  author    = {Chatterjee, Sourav and Diaconis, Persi},
  journal   = {The Annals of Applied Probability},
  title     = {The sample size required in importance sampling},
  year      = {2018},
  number    = {2},
  pages     = {1099--1135},
  volume    = {28},
  publisher = {JSTOR},
}

@Article{Burda2015,
  author  = {Burda, Yuri and Grosse, Roger and Salakhutdinov, Ruslan},
  journal = {arXiv preprint arXiv:1509.00519},
  title   = {Importance weighted autoencoders},
  year    = {2015},
}

@Article{Daudel2023,
  author  = {Daudel, Kam{\'e}lia and Benton, Joe and Shi, Yuyang and Doucet, Arnaud},
  journal = {Journal of Machine Learning Research},
  title   = {Alpha-divergence variational inference meets importance weighted auto-encoders: Methodology and asymptotics},
  year    = {2023},
  number  = {243},
  pages   = {1--83},
  volume  = {24},
}

@Article{Li2016,
  author  = {Li, Yingzhen and Turner, Richard E},
  journal = {Advances in neural information processing systems},
  title   = {R{\'e}nyi divergence variational inference},
  year    = {2016},
  volume  = {29},
}

@Article{Wang2025AdaptiveAnnealing,
  author        = {Wang, Yihang and Chi, Chris and Dinner, Aaron R.},
  journal       = {arXiv preprint arXiv:2505.03652},
  title         = {Mitigating Mode Collapse in Normalizing Flows by Annealing with an Adaptive Schedule: Application to Parameter Estimation},
  year          = {2025},
  archiveprefix = {arXiv},
  eprint        = {2505.03652},
}

@Article{Andrade2024b,
  author    = {Andrade, Daniel},
  journal   = {Machine Learning: Science and Technology},
  title     = {Stabilizing training of affine coupling layers for high-dimensional variational inference},
  year      = {2024},
  number    = {4},
  pages     = {045066},
  volume    = {5},
  publisher = {IOP Publishing},
}

@Article{Zhang2022,
  author  = {Zhang, Lu and Carpenter, Bob and Gelman, Andrew and Vehtari, Aki},
  journal = {Journal of Machine Learning Research},
  title   = {Pathfinder: Parallel quasi-Newton variational inference},
  year    = {2022},
  number  = {306},
  pages   = {1--49},
  volume  = {23},
}

@inproceedings{Renyi1961,
  author    = {R{\'e}nyi, Alfr{\'e}d},
  title     = {On Measures of Entropy and Information},
  booktitle = {Proceedings of the Fourth Berkeley Symposium on
               Mathematical Statistics and Probability},
  volume    = {1},
  pages     = {547--561},
  publisher = {University of California Press},
  year      = {1961},
  url       = {https://static.renyi.hu/renyi_cikkek/1961_on_measures_of_entropy_and_information.pdf}
}

@article{FinkeThiery2019,
  author  = {Finke, Axel and Thiery, Alexandre H.},
  title   = {On Importance-Weighted Autoencoders},
  journal = {arXiv preprint arXiv:1907.10477},
  year    = {2019},
  url     = {https://arxiv.org/abs/1907.10477}
}

@article{DaudelRoueff2026v2,
  author  = {Daudel, Kam{\'e}lia and Roueff, Fran{\c{c}}ois},
  title   = {Learning with Importance Weighted Variational Inference:
             Asymptotics for Gradient Estimators of the {VR-IWAE} Bound},
  journal = {arXiv preprint arXiv:2410.12035v2},
  year    = {2026},
  note    = {Version 2, revised 27 May 2026},
  url     = {https://arxiv.org/abs/2410.12035v2}
}

@misc{DasGuptaEssentialAsymptotics,
  author       = {DasGupta, Anirban},
  title        = {Essential Asymptotics and Applications},
  howpublished = {Author-hosted chapter manuscript, Purdue University},
  year         = {n.d.},
  note         = {Chapter 7; Theorem 7.4, printed p.~219 (PDF p.~7)},
  url          = {https://www.stat.purdue.edu/~dasgupta/essasy.pdf\#page=7}
}

@techreport{Minka2005,
  author      = {Minka, Tom},
  title       = {Divergence Measures and Message Passing},
  institution = {Microsoft Research},
  number      = {MSR-TR-2005-173},
  year        = {2005},
}

@book{Amari1985,
  author    = {Amari, Shun-ichi},
  title     = {Differential-Geometrical Methods in Statistics},
  series    = {Lecture Notes in Statistics},
  volume    = {28},
  publisher = {Springer},
  year      = {1985},
}

@article{Mortier2015,
  author  = {Mortier, A. and Faria, J. P. and Correia, C. M. and
             Santerne, A. and Santos, N. C.},
  title   = {{BGLS}: A {Bayesian} formalism for the generalised {Lomb-Scargle} periodogram},
  journal = {Astronomy \& Astrophysics},
  year    = {2015},
  volume  = {573},
  pages   = {A101},
  doi     = {10.1051/0004-6361/201424908}
}

@article{Olspert2018,
  author  = {Olspert, N. and Pelt, J. and K{\"a}pyl{\"a}, M. J. and Lehtinen, J.},
  title   = {Estimating activity cycles with probabilistic methods.
             {I}. {Bayesian} generalised {Lomb-Scargle} periodogram with trend},
  journal = {Astronomy \& Astrophysics},
  year    = {2018},
  volume  = {615},
  pages   = {A111},
  doi     = {10.1051/0004-6361/201732524}
}

@article{Feng2017,
  author  = {Feng, F. and Tuomi, M. and Jones, H. R. A.},
  title   = {{Agatha}: Disentangling periodic signals from correlated noise
             in a periodogram framework},
  journal = {Monthly Notices of the Royal Astronomical Society},
  year    = {2017},
  volume  = {470},
  number  = {4},
  pages   = {4794--4814},
  doi     = {10.1093/mnras/stx1126}
}

@misc{Gerritsma1981,
  author       = {Gerritsma, J. and Onnink, R. and Versluis, A.},
  title        = {{Yacht Hydrodynamics}},
  year         = {1981},
  howpublished = {UCI Machine Learning Repository},
  url          = {https://doi.org/10.24432/C5XG7R}
}

@article{PiironenVehtari2017,
  author  = {Piironen, Juho and Vehtari, Aki},
  title   = {Sparsity information and regularization in the horseshoe and other shrinkage priors},
  journal = {Electronic Journal of Statistics},
  year    = {2017},
  volume  = {11},
  number  = {2},
  pages   = {5018--5051},
  doi     = {10.1214/17-EJS1337SI}
}

@inproceedings{MagnussonEtAl2025,
  author    = {Magnusson, M{\aa}ns and Torgander, Jakob and B{\"u}rkner, Paul-Christian and
               Zhang, Lu and Carpenter, Bob and Vehtari, Aki},
  title     = {{posteriorDB}: Testing, Benchmarking and Developing Bayesian Inference Algorithms},
  booktitle = {Proceedings of the 28th International Conference on Artificial Intelligence and Statistics},
  year      = {2025},
  series    = {Proceedings of Machine Learning Research},
  volume    = {258},
  pages     = {1198--1206},
  publisher = {PMLR},
  url       = {https://proceedings.mlr.press/v258/magnusson25a.html}
}

@article{DelMoralDoucetJasra2006,
  author  = {Del Moral, Pierre and Doucet, Arnaud and Jasra, Ajay},
  title   = {Sequential {Monte Carlo} Samplers},
  journal = {Journal of the Royal Statistical Society: Series B (Statistical Methodology)},
  year    = {2006},
  volume  = {68},
  number  = {3},
  pages   = {411--436},
  doi     = {10.1111/j.1467-9868.2006.00553.x}
}

@article{JasraEtAl2011,
  author  = {Jasra, Ajay and Stephens, David A. and Doucet, Arnaud and Tsagaris, Theodoros},
  title   = {Inference for {L\'evy}-Driven Stochastic Volatility Models via
             Adaptive Sequential {Monte Carlo}},
  journal = {Scandinavian Journal of Statistics},
  year    = {2011},
  volume  = {38},
  number  = {1},
  pages   = {1--22},
  doi     = {10.1111/j.1467-9469.2010.00723.x}
}

@article{CabezasEtAl2024BlackJAX,
  author  = {Cabezas, Alberto and Corenflos, Adrien and Lao, Junpeng and Louf, R{\'e}mi},
  title   = {{BlackJAX}: Composable {Bayesian} Inference in {JAX}},
  journal = {arXiv preprint arXiv:2402.10797v1},
  year    = {2024},
  url     = {https://arxiv.org/abs/2402.10797v1}
}

@inproceedings{PaszkeEtAl2019,
  author    = {Paszke, Adam and Gross, Sam and Massa, Francisco and Lerer, Adam
               and Bradbury, James and Chanan, Gregory and Killeen, Trevor and
               Lin, Zeming and Gimelshein, Natalia and Antiga, Luca and
               Desmaison, Alban and Kopf, Andreas and Yang, Edward and
               DeVito, Zachary and Raison, Martin and Tejani, Alykhan and
               Chilamkurthy, Sasank and Steiner, Benoit and Fang, Lu and
               Bai, Junjie and Chintala, Soumith},
  title     = {{PyTorch}: An Imperative Style, High-Performance Deep Learning Library},
  booktitle = {Advances in Neural Information Processing Systems},
  volume    = {32},
  pages     = {8024--8035},
  publisher = {Curran Associates, Inc.},
  year      = {2019},
  url       = {https://papers.nips.cc/paper_files/paper/2019/hash/bdbca288fee7f92f2bfa9f7012727740-Abstract.html}
}

\clearpage

\appendix

\section{Relationship between SNR and MSE} \label{appendix_relationship_SNR_MSE}

Fix $\boldsymbol\eta$, $\alpha\in[0,1]$, and a coordinate $i$.
Let $\gamma := \frac{\partial}{\partial \eta_i} D_\alpha(p_*\Vert q_{\boldsymbol\eta})$ denote the true gradient component and assume $\gamma\neq0$.
As in Section~\ref{sec_variance_analysis}, we write $\text{PathG}_\alpha$ for $(\text{PathG}_\alpha)_i$.
With $n$ i.i.d.\ samples, the relative mean squared error of this estimator is
\[
    \mathrm{MSE}_{\mathrm{rel}}(\text{PathG}_\alpha)
    :=\frac{\mathbb E[(\text{PathG}_\alpha-\gamma)^2]}{\gamma^2}.
\]
Suppose the population path-gradient identity~\eqref{eq_renyi_path_gradient_exact} holds for coordinate $i$.
Under the assumptions of Proposition~\ref{thm:renyi_path_snr}, for fixed $d$ as $n\to\infty$,
\[
    \mathrm{MSE}_{\mathrm{rel}}(\text{PathG}_\alpha)=1-\mathrm{SNR}(\text{PathG}_\alpha)+o(n^{-1}).
\]

\begin{proof}
We consider $d$ fixed, and investigate the asymptotic behaviour with respect to the number of samples $n$.
For a draw $\mathbf z\sim q_0$, let $\omega(\mathbf z)=w(\mathbf z)^\alpha$.
The numerator summand for coordinate $i$ in Equation~\eqref{eq_s_h_usage} is
\[
    v(\mathbf z)=\omega(\mathbf z)
    \left.\frac{\partial}{\partial\boldsymbol\theta}
    \log\frac{p(\boldsymbol\theta,D)}{q_{\boldsymbol\eta}(\boldsymbol\theta)}
    \right|_{\boldsymbol\theta=f_{\boldsymbol\eta}(\mathbf z)}
    \frac{\partial f_{\boldsymbol\eta}(\mathbf z)}{\partial\eta_i}.
\]
Write $\mu_v=\mathbb E_{q_0}[v]$ and $\mu_\omega=\mathbb E_{q_0}[\omega]>0$.
Taking coordinate $i$ in the population gradient identity~\eqref{eq_renyi_path_gradient_exact}
gives $\gamma=-\mu_v/\mu_\omega$. In the estimator~\eqref{eq_renyi_path_gradient_estimator},
each expectation is replaced by its sample mean, so
\[
    G_n:=\text{PathG}_\alpha
    =-\frac{n^{-1}\sum_{k=1}^n v(\mathbf z_k)}
            {n^{-1}\sum_{k=1}^n \omega(\mathbf z_k)}
    =-R_n.
\]

Subtracting the true gradient from the expected estimator and using
Equation~\eqref{eq:Ev_over_w} gives the bias
\begin{align*}
    b_n&:=\mathbb E[G_n]-\gamma
        =-\left(\mathbb E[R_n]-\frac{\mu_v}{\mu_\omega}\right) \\
       &=\frac{1}{n}\left(
           \frac{\mathrm{Cov}(v,\omega)}{\mu_\omega^2}
           -\frac{\mu_v\,\V[\omega]}{\mu_\omega^3}
         \right)+o(n^{-1}).
\end{align*}

For the variance, note that $\V[G_n] = \V[-R_n]=\V[R_n]$. Therefore, using Equation~\eqref{eq:VarRn_expansion}, we have 
\begin{align*}
V_n&:=\V[G_n]
=
\frac{1}{n}\left(
\frac{\mathbb{V}[v]}{\mu_\omega^{2}}
+\frac{\mu_v^{2}\,\mathbb{V}[\omega]}{\mu_\omega^{4}}
-\frac{2\mu_v\,\mathrm{Cov}(v,\omega)}{\mu_\omega^{3}}
\right)
+o\!\left(\frac{1}{n}\right).
\end{align*}

At fixed $d$, since $\mu_\omega, \mu_v, \mathbb{V}[\omega], \mathbb{V}[v] \in O(1)$, we have that 
$b_n \in O(n^{-1})$, $b_n^2 \in O(n^{-2})$, and $V_n \in O(n^{-1})$.
Using the bias-variance decomposition of the mean squared error, we get
\[
    \mathrm{MSE}_{\mathrm{rel}}(G_n)
    =\frac{V_n+b_n^2}{\gamma^2}
    =\frac{V_n}{\gamma^2}+O(n^{-2}).
\]
For the SNR, Equation~\eqref{eq_snr_definition} gives
\[
    1-\mathrm{SNR}(G_n)
    =\frac{\mathbb E[G_n^2]-(\mathbb E[G_n])^2}{\mathbb E[G_n^2]}
    =\frac{V_n}{\mathbb E[G_n^2]}.
\]
Next, note that 
\begin{align} \label{eq_MSE_SNR_helper}
    \mathbb E[G_n^2]-\gamma^2
    =V_n+(\gamma+b_n)^2-\gamma^2
    =V_n+2\gamma b_n+b_n^2=O(n^{-1}).
\end{align}
From Equation \eqref{eq_MSE_SNR_helper}, we have that $\mathbb E[G_n^2] \to \gamma^2 > 0$, for $n \rightarrow \infty$.
Moreover, from Equation \eqref{eq_MSE_SNR_helper} and $V_n \in O(n^{-1})$ we get that $V_n\bigl( \mathbb E[G_n^2] - \gamma^2 \bigr) \in O(n^{-2})$.
As a consequence, we arrive at 
\begin{align*}
 \mathrm{MSE}_{\mathrm{rel}}(G_n) &= 1-\mathrm{SNR}(G_n) - \frac{V_n}{\mathbb E[G_n^2]} + \frac{V_n}{\gamma^2} + O(n^{-2})\\
 &= 1-\mathrm{SNR}(G_n) + \frac{V_n\bigl( \mathbb E[G_n^2] - \gamma^2 \bigr)}{\gamma^2\,\mathbb E[G_n^2]} + O(n^{-2})\\
&= 1-\mathrm{SNR}(G_n) + O(n^{-2}) \, .
\end{align*}
\end{proof}

\subsection{Comparison with the VR-IWAE gradient estimator}\label{app:vr_iwae_mse}

Fix $\boldsymbol\eta$ and draw $\mathbf z_1,\ldots,\mathbf z_n$ independently from $q_0$.
For $0<\alpha<1$, let $g_\alpha:=\nabla_{\boldsymbol\eta}D_\alpha(p_*\Vert q_{\boldsymbol\eta})$ with $p_*=p(\cdot\mid D)$.
Write $w_k=w(\mathbf z_k)$ for the importance weights in Equation~\eqref{eq_renyi_path_gradient_estimator}, assumed positive and finite almost surely.
In our notation, the VR-IWAE bound of order $1-\alpha$ and its population limit are
\begin{align*}
    \mathcal L_n^{(1-\alpha)}
    &=\frac{1}{\alpha}\mathbb E\!\left[\log\!\left(\frac{1}{n}\sum_{k=1}^n w_k^\alpha\right)\right],\\
    \mathrm{VR}^{(1-\alpha)}
    &=\frac{1}{\alpha}\log\mathbb E[w_1^\alpha]
      =\log p(D)-(1-\alpha)D_\alpha(p_*\Vert q_{\boldsymbol\eta}).
\end{align*}
From the last equation, we see that
\[
    G_\alpha:=\nabla_{\boldsymbol\eta}\mathrm{VR}^{(1-\alpha)}=-(1-\alpha)\,g_\alpha \, .
\]
At each $\alpha$, we compare the estimators by their mean squared error with respect to $G_\alpha$, and 
$\mathrm{MSE}(T):=\mathbb E\|T-G_\alpha\|^2$.
The VR-IWAE estimator targets $\nabla_{\boldsymbol\eta}\mathcal L_n^{(1-\alpha)}$, which tends to $G_\alpha$ as $n\to\infty$.
Our estimator $\text{PathG}_\alpha$ targets $g_\alpha$. 
Following \citet[Equations~(15)--(16)]{DaudelRoueff2026v2}, with a single replicate ($M=1$)
and their $\alpha$, $N$, $x$, $z$, $\phi$ and $\varepsilon$ replaced by
$1-\alpha$, $n$, $D$, $\boldsymbol\theta$, $\boldsymbol\eta$ and $\mathbf z$, the doubly reparameterized VR-IWAE estimator is
\begin{align*}
    \widehat G_{\mathrm{VR},\alpha}
    &= \sum_{k=1}^n h_k(\alpha)\,
       \Big[\frac{\partial}{\partial\boldsymbol\eta'}\log w_{\boldsymbol\eta}\big(f_{\boldsymbol\eta'}(\mathbf z_k)\big)\Big]\Big|_{\boldsymbol\eta'=\boldsymbol\eta},\\
    h_k(\alpha)
    &:= (1-\alpha)\,r_k(\alpha)+\alpha\,r_k(\alpha)^2,
    \qquad r_k(\alpha):=\frac{w_k^\alpha}{\sum_{j=1}^n w_j^\alpha},
\end{align*}
where $w_{\boldsymbol\eta}(\boldsymbol\theta):=p(\boldsymbol\theta,D)/q_{\boldsymbol\eta}(\boldsymbol\theta)$,
so that $w_k=w_{\boldsymbol\eta}(f_{\boldsymbol\eta}(\mathbf z_k))$.
The derivative with respect to $\boldsymbol\eta'$ acts only through the sample path $f_{\boldsymbol\eta'}(\mathbf z_k)$,
while $q_{\boldsymbol\eta}$ in the weight keeps the parameter $\boldsymbol\eta$.

Let $U_k$ be the negative path derivative of $\log w_k$ through $f_{\boldsymbol\eta}(\mathbf z_k)$
in Equation~\eqref{eq_renyi_path_gradient_estimator}, that is,
\[
    U_k:=-\Big(\frac{\partial}{\partial\boldsymbol\theta}\log\frac{p(\boldsymbol\theta,D)}{q_{\boldsymbol\eta}(\boldsymbol\theta)}\Big|_{\boldsymbol\theta=f_{\boldsymbol\eta}(\mathbf z_k)}\Big)
    \Big(\frac{\partial}{\partial\boldsymbol\eta}f_{\boldsymbol\eta}(\mathbf z_k)\Big).
\]
Thus our estimator can be written as $\text{PathG}_\alpha=\sum_{k=1}^n r_k(\alpha)U_k$, and we define
$\widehat G_{\mathrm{PathG},\alpha}:=-(1-\alpha)\,\text{PathG}_\alpha$.
Furthermore, we have
\begin{align*}
    \widehat G_{\mathrm{VR},\alpha} &= - \sum_{k=1}^n h_k(\alpha) U_k \\
    &= \widehat G_{\mathrm{PathG},\alpha}-\alpha\,C_\alpha \\
    &= - (1-\alpha)\,\text{PathG}_\alpha -\alpha\,C_\alpha \, .
\end{align*}
where we defined $C_\alpha:=\sum_{k=1}^n r_k(\alpha)^2 U_k$.
The VR-IWAE estimator is therefore our estimator plus the extra term $-\alpha C_\alpha$.

For fixed $n$, assume $\mathbb E\|U_1\|^2<\infty$, that $g_\alpha$ stays bounded as
$\alpha\uparrow1$, and that $\mathbb P(C_1\ne0)>0$. 
Let $B_n:=\max_{1\le k\le n}\|U_k\|$. Since the weights $r_k(\alpha)$ are nonnegative and sum to one,
$\|\text{PathG}_\alpha\|\le\sum_{k=1}^n r_k(\alpha)\|U_k\|\le B_n$.
We also have $\|C_\alpha\|\le B_n$ because $\sum_{k=1}^n r_k(\alpha)^2\le 1$.
Since $B_n^2\le\sum_{k=1}^n\|U_k\|^2$ and the $U_k$ are identically distributed,
$\mathbb E[ B_n^2] \le n\mathbb E\|U_1\|^2<\infty$.
The errors of the two estimators are
\begin{align*}
    \widehat G_{\mathrm{PathG},\alpha}-G_\alpha
    &=-(1-\alpha)(\text{PathG}_\alpha-g_\alpha),\\
    \widehat G_{\mathrm{VR},\alpha}-G_\alpha
    &=-(1-\alpha)(\text{PathG}_\alpha-g_\alpha)-\alpha\,C_\alpha .
\end{align*}
With $g_\alpha$ fixed across Monte Carlo batches, the triangle inequality and
$(a+b)^2\le 2(a^2+b^2)$ give
\begin{align*}
    \mathrm{MSE}(\widehat G_{\mathrm{PathG},\alpha})
    &=\mathbb E\!\left[\|\widehat G_{\mathrm{PathG},\alpha}-G_\alpha\|^2\right]\\
    &=(1-\alpha)^2\,\mathbb E\!\left[\|\text{PathG}_\alpha-g_\alpha\|^2\right]\\
    &\le(1-\alpha)^2\,\mathbb E\!\left[(B_n+\|g_\alpha\|)^2\right]\\
    &\le 2(1-\alpha)^2\bigl(\mathbb E [B_n^2]+\|g_\alpha\|^2\bigr).
\end{align*}
The upper bound tends to zero as $\alpha\uparrow1$ because $\mathbb E [B_n^2]<\infty$ and $g_\alpha$ stays bounded.
Next, we note that $\lim_{\alpha\uparrow1}\mathbb E[ \|C_\alpha \|^2 ] = \mathbb E[ \lim_{\alpha\uparrow1} \| C_\alpha \|^2 ]$ 
due to the dominant convergence theorem, since we have $\|C_\alpha \|^2 \leq B_n^2$ and $\mathbb E [B_n^2] <\infty$.
Therefore, we have
\begin{align*}
    \lim_{\alpha\uparrow1}\mathrm{MSE}(\widehat G_{\mathrm{VR},\alpha})
    &=\lim_{\alpha\uparrow1}\mathbb E\!\left[
        \|\widehat G_{\mathrm{VR},\alpha}-G_\alpha\|^2
    \right]\\
    &=\mathbb E[ \|C_1\|^2 ]>0 .
\end{align*}
Thus our estimator has strictly smaller MSE for all $\alpha$ sufficiently close to $1$.

\section{Assumptions for Path Gradient Consistency and High Dimensional Analysis} \label{app_assumptions}

Assumption \ref{ass:renyi_densities} summarizes our basic assumptions on the normalizing flow and target distributions. These are rather weak and fulfilled by the Real NVP and Bayesian posteriors that we consider in our experiments.

\begin{assumption}[Target and variational family]
\label{ass:renyi_densities}
The target has a finite, positive normalizing constant,
$0<p(D)=\int p(\boldsymbol\theta,D)\,d\boldsymbol\theta<\infty$.
For every $\boldsymbol\eta \in\mathcal H$, the densities
$p(\boldsymbol\theta,D)$ and $q_{\boldsymbol\eta}(\boldsymbol\theta)$ are
positive and continuously differentiable in $\boldsymbol\theta$
The density $q_{\boldsymbol\eta}(\boldsymbol\theta)$ is also continuously
differentiable in $\boldsymbol\eta$.
For $q_0$-almost every $\mathbf z$, the map
$\boldsymbol\eta\mapsto f_{\boldsymbol\eta}(\mathbf z)$ is continuously
differentiable.
\end{assumption}

For the next four assumptions, let $\mathbf e_i$ be the $i$th unit vector
and write $\boldsymbol\eta(t)=\boldsymbol\eta+t\mathbf e_i$. 
We assume there exists some $\epsilon > 0$, for which the Assumptions \ref{ass:renyi_total_domination}--\ref{ass:renyi_density_domination} hold for all $i \in \{1,\ldots,m\}$.
These assumptions ensure that the relevant integrands can be bounded in the neighborhood of any point, which allows us to invoke the dominant convergence theorem to interchange derivative and expectation. These type of assumptions are not unusual, and also used in \citep{DaudelRoueff2026v2}.

\begin{assumption}[Domination of the total derivative]
\label{ass:renyi_total_domination}
Both the variational density parameter and the normalizing flow vary with $t$.  We require
\begin{equation}
    \mathbb E_{q_0}\!\left[
        \sup_{|t|<\epsilon}\left|
        \frac{d}{dt}
        \left(
        \frac{p(f_{\boldsymbol\eta(t)}(\mathbf z),D)}
             {q_{\boldsymbol\eta(t)}(f_{\boldsymbol\eta(t)}(\mathbf z))}
        \right)^\alpha
        \right|\right]<\infty.
    \label{eq:renyi_drep_total_domination}
\end{equation}
\end{assumption}

\begin{assumption}[Domination of the path derivative]
\label{ass:renyi_path_domination}
The variational density parameter is held fixed at $\boldsymbol\eta$, while the
evaluation point $f_{\boldsymbol\eta(t)}(\mathbf z)$ varies with $t$.
We require
\begin{equation}
    \mathbb E_{q_0}\!\left[
        \sup_{|t|<\epsilon}\left|
        \frac{d}{dt}
        \left(
        \frac{p(f_{\boldsymbol\eta(t)}(\mathbf z),D)}
             {q_{\boldsymbol\eta}(f_{\boldsymbol\eta(t)}(\mathbf z))}
        \right)^\alpha
        \right|\right]<\infty.
    \label{eq:renyi_drep_path_domination}
\end{equation}
\end{assumption}

\begin{assumption}[Domination of the powered density derivative]
\label{ass:renyi_density_domination}
The evaluation point $\boldsymbol\theta$ is held fixed while the
variational density parameter varies with $t$.  We require
\begin{equation}
    \int p(\boldsymbol\theta,D)^\alpha
        \sup_{|t|<\epsilon}\left|
        \frac{d}{dt}
        q_{\boldsymbol\eta(t)}(\boldsymbol\theta)^{1-\alpha}
        \right|\,d\boldsymbol\theta<\infty.
    \label{eq:renyi_drep_density_domination}
\end{equation}
\end{assumption}

\begin{assumption}[KL endpoints]
\label{ass:kl_endpoint_domination}
In each supremum below, $\tilde{\eta}_j=\eta_j$ for every $j\ne i$.
At $\alpha=0$, assume $\mathrm{KL}(q_{\boldsymbol\eta}\Vert p_*)<\infty$ and require
\[
    \mathbb E_{q_0}\!\left[\sup_{|\tilde{\eta}_i-\eta_i|<\epsilon}
    \left|\frac{\partial}{\partial\tilde{\eta}_i}\log
    \frac{p(f_{\tilde{\boldsymbol\eta}}(\mathbf z),D)}
         {q_{\tilde{\boldsymbol\eta}}(f_{\tilde{\boldsymbol\eta}}(\mathbf z))}
    \right|\right]<\infty.
\]
At $\alpha=1$, assume $\mathrm{KL}(p_*\Vert q_{\boldsymbol\eta})<\infty$ and require
\[
    \mathbb E_{p_*}\!\left[\sup_{|\tilde{\eta}_i-\eta_i|<\epsilon}
    \left|\frac{\partial}{\partial\tilde{\eta}_i}\log q_{\tilde{\boldsymbol\eta}}(\boldsymbol\theta)\right|\right]<\infty.
\]
\end{assumption}

\section{Proofs}\label{app:proofs}

\renyiKlEndpoints*

\begin{proof}
First define $\ell :=\log(\frac{p_*(\boldsymbol\theta)}{q_{\boldsymbol\eta}(\boldsymbol\theta)})$ and
$Z(\alpha) :=\int p_*(\boldsymbol\theta)^\alpha q_{\boldsymbol\eta}(\boldsymbol\theta)^{1-\alpha}
\,d\boldsymbol\theta$.  Note that 
\begin{align} \label{eq_Dalpha_exp_for_kl_proof}
D_\alpha(p_*\Vert q_{\boldsymbol\eta}) = \frac{\log Z(\alpha)}{\alpha(\alpha - 1)} \, .
\end{align}
The assumptions $\mathrm{KL}(q_{\boldsymbol\eta}\Vert p_*) < \infty$ and
$\mathrm{KL}(p_*\Vert q_{\boldsymbol\eta}) < \infty$ imply that
$(p_*+q_{\boldsymbol\eta})|\ell|$ is integrable. Furthermore, for $0\leq\alpha\leq1$,
using the arithmetic--geometric mean inequality (see e.g. 
\citep[p.~78]{boyd2004convex}), we get
\begin{align}
    p_*^\alpha q_{\boldsymbol\eta}^{1-\alpha}
    &\leq \bigl(\alpha p_*+(1-\alpha)q_{\boldsymbol\eta}\bigr) 
    \leq (p_*+q_{\boldsymbol\eta}) \, , \text{and consequently} \label{eq_simple_bound} \\
     p_*^\alpha q_{\boldsymbol\eta}^{1-\alpha}|\ell|
    &\leq \bigl(\alpha p_*+(1-\alpha)q_{\boldsymbol\eta}\bigr)|\ell|
    \leq (p_*+q_{\boldsymbol\eta})|\ell|\, . \label{eq_adv_bound} 
\end{align}
Due to the bound in \eqref{eq_simple_bound}, $p_*^\alpha q_{\boldsymbol\eta}^{1-\alpha}$ can be bounded by an integrable function independent of $\alpha$, which allows us to apply the dominated convergence theorem, to get
\begin{align*}
\lim_{\alpha\downarrow0} \log Z(\alpha) = \log (\int \lim_{\alpha\downarrow0} \Big( p_*(\boldsymbol\theta)^\alpha q_{\boldsymbol\eta}(\boldsymbol\theta)^{1-\alpha} \Big)
\,d\boldsymbol\theta) = 0 \, ,
\end{align*}
and, analogously, $\lim_{\alpha \uparrow 1} \log Z(\alpha) = 0$.
Therefore, we can apply l'H\^opital's rule to Equation \eqref{eq_Dalpha_exp_for_kl_proof}, to evaluate the limits $\lim_{\alpha\downarrow0} D_\alpha(p_*\Vert q_{\boldsymbol\eta})$, and $\lim_{\alpha\uparrow 1} D_\alpha(p_*\Vert q_{\boldsymbol\eta})$. 

For evaluating $\frac{\partial}{\partial \alpha} \log Z(\alpha)$, first note that 
\begin{align*}
\frac{\partial}{\partial \alpha} \Big( p_*(\boldsymbol\theta)^\alpha q_{\boldsymbol\eta}(\boldsymbol\theta)^{1-\alpha} \Big) = p_*(\boldsymbol\theta)^\alpha q_{\boldsymbol\eta}(\boldsymbol\theta)^{1-\alpha} \log \Big( \frac{p_*(\boldsymbol\theta)}{q_{\boldsymbol\eta}(\boldsymbol\theta)} \Big) 
\end{align*}
Due to the bound in \eqref{eq_adv_bound} and the mean value theorem, we can apply the dominated convergence theorem, to exchange derivative and integral, and therefore get
\begin{align*}
\frac{\partial}{\partial \alpha} \log Z(\alpha) =\frac{1}{Z(\alpha)} \int p_*(\boldsymbol\theta)^\alpha q_{\boldsymbol\eta}(\boldsymbol\theta)^{1-\alpha} \log \Big(\frac{p_*(\boldsymbol\theta)}{q_{\boldsymbol\eta}(\boldsymbol\theta)} \Big) d\boldsymbol\theta \, .
\end{align*}
Moreover, noting that $Z(1) = Z(0) = 1$, we have as a consequence that  
\begin{align*}
\lim_{\alpha \uparrow 1} \frac{\partial}{\partial \alpha} \log Z(\alpha)  = \mathrm{KL}(p_*\Vert q_{\boldsymbol\eta}) \, ,
\end{align*}
and
\begin{align*}
\lim_{\alpha \downarrow 0}\frac{\partial}{\partial \alpha} \log Z(\alpha)  = - \mathrm{KL}( q_{\boldsymbol\eta} \Vert p_*) \, .
\end{align*}
Since $\lim_{\alpha \uparrow 1} \frac{\partial}{\partial \alpha} \Big( \alpha(\alpha - 1) \Big)  = 1$ and $\lim_{\alpha \downarrow 0} \frac{\partial}{\partial \alpha} \Big( \alpha(\alpha - 1) \Big)= -1$, we get the desired result.
\end{proof}

\pathGradientConsistency*

\begin{proof}
Let $\boldsymbol\theta=f_{\boldsymbol\eta}(\mathbf z)$ with
$\mathbf z\sim q_0$, and
\begin{align*}
    R_{\boldsymbol\eta}(\boldsymbol\theta)
    &:=\frac{p(\boldsymbol\theta,D)}
             {q_{\boldsymbol\eta}(\boldsymbol\theta)},
    &w(\mathbf z)&:=R_{\boldsymbol\eta}
        (f_{\boldsymbol\eta}(\mathbf z)).
\end{align*}
Fix a coordinate $i$, and define 
\[
    H_i(\mathbf z) := \left.\frac{\partial}{\partial\boldsymbol\theta}
    \log R_{\boldsymbol\eta}(\boldsymbol\theta)\right|_{\boldsymbol\theta=f_{\boldsymbol\eta}(\mathbf z)}
    \frac{\partial f_{\boldsymbol\eta}(\mathbf z)}{\partial\eta_i}.
\]
Differentiating the log density ratio at fixed $\mathbf z$ gives
\begin{align}
\frac{\partial}{\partial\eta_i} \log w  
   &=  \frac{\partial}{\partial\eta_i}\log
    \frac{p(f_{\boldsymbol\eta}(\mathbf z),D)}
         {q_{\boldsymbol\eta}(f_{\boldsymbol\eta}(\mathbf z))}  \nonumber \\
    &= H_i(\mathbf z)
      -\left.\frac{\partial}{\partial\eta_i}\log q_{\boldsymbol\eta}(\boldsymbol\theta)
       \right|_{\boldsymbol\theta=f_{\boldsymbol\eta}(\mathbf z)} \, . \label{eq_bound_helper}
\end{align}

The case $\alpha = 0$ and $\alpha = 1$ correspond in essence to the results of \citep{Roeder2017,Vaitl2022}, but for completeness we prove these cases here as well.

For $\alpha=0$, differentiating $D_0=\log p(D)-\mathbb E_{q_0}[\log w]$, we get
\begin{align*}
    \frac{\partial}{\partial\eta_i} D_0
    &= -\mathbb E_{q_0}[H_i]
       +\mathbb E_{q_{\boldsymbol\eta}}\!\left[ \frac{\partial}{\partial_{\eta_i}} \log q_{\boldsymbol\eta}(\boldsymbol\theta)\right]\\
    &= -\mathbb E_{q_0}[H_i]
       +\int \frac{\partial}{\partial_{\eta_i}}  q_{\boldsymbol\eta}(\boldsymbol\theta)\,d\boldsymbol\theta
     = -\mathbb E_{q_0}[H_i] \, , 
\end{align*}
where we used that by Assumption~\ref{ass:renyi_density_domination} we can apply to dominant convergence theorem, and thus the integral equals $\frac{\partial}{\partial_{\eta_i}} \int q_{\boldsymbol\eta}(\boldsymbol\theta)\,d\boldsymbol\theta=0$.
Moreover, from Equation \eqref{eq_bound_helper} and the bounds in Assumption~\ref{ass:kl_endpoint_domination} and \ref{ass:renyi_density_domination}, we have $\mathbb E_{q_0}[|H_i|]<\infty$, which ensures almost sure convergence by the strong law of large numbers.

For $\alpha=1$, changing variables to $\boldsymbol\theta=f_{\boldsymbol\eta}(\mathbf z)$ gives
\[
    \mathbb E_{q_0}\!\left[R_{\boldsymbol\eta}(f_{\boldsymbol\eta}(\mathbf z))\right]
    =\int p(\boldsymbol\theta,D)\,d\boldsymbol\theta=p(D)
\]
for every $\boldsymbol\eta\in\mathcal H$.
Assumption~\ref{ass:renyi_path_domination} gives $\mathbb E_{q_0}[|wH_i|]<\infty$.
Since $p(D)$ is independent of $\boldsymbol\eta$, the derivative of $\mathbb E_{q_0}[w]$ is zero.
Assumption~\ref{ass:renyi_total_domination} lets us differentiate under the expectation.
Using Equation~\eqref{eq_bound_helper} then gives
\begin{align*}
    0 &= \frac{\partial}{\partial\eta_i}\mathbb E_{q_0}[w]
       = \mathbb E_{q_0}\!\left[\frac{\partial }{\partial\eta_i} w \right]
       = \mathbb E_{q_0}\!\left[w\frac{\partial}{\partial\eta_i} \log w \right] \\
      &= \mathbb E_{q_0}[w H_i] - \mathbb E_{q_0}\!\left[ w(\mathbf z) \frac{\partial}{\partial\eta_i} \log q_{\boldsymbol\eta}(\boldsymbol\theta) \right].
\end{align*}
Therefore, we have that 
\begin{align*}
    \mathbb E_{q_0}[wH_i] &= \mathbb E_{q_0}\!\left[
         w(\mathbf z)\left.\frac{\partial}{\partial\eta_i}\log q_{\boldsymbol\eta}(\boldsymbol\theta)
         \right|_{\boldsymbol\theta=f_{\boldsymbol\eta}(\mathbf z)}\right] \\
         &= \mathbb E_{q_{\boldsymbol\eta}} \!\left[
         \frac{p(\boldsymbol\theta,D)}{q_{\boldsymbol\eta}(\boldsymbol\theta)} \frac{\partial}{\partial\eta_i} \log q_{\boldsymbol\eta}(\boldsymbol\theta) \right] \\
          &= p(D)\mathbb E_{p_*}\!\left[
       \frac{\partial}{\partial\eta_i}\log q_{\boldsymbol\eta}(\boldsymbol\theta)\right] \, .
\end{align*}
Differentiating $D_1=\mathbb E_{p_*}[\log(\frac{p_*}{q_{\boldsymbol\eta}})]$, we get
\[
    \frac{\partial}{\partial\eta_i} D_1
    = -\mathbb E_{p_*}\!\left[\frac{\partial}{\partial\eta_i}
       \log q_{\boldsymbol\eta}(\boldsymbol\theta)\right]
    = -\frac{\mathbb E_{q_0}[wH_i]}{p(D)}.
\]
For the numerator, Assumption~\ref{ass:renyi_path_domination} at $\alpha=1$ gives $\mathbb E_{q_0}[|wH_i|]<\infty$.
For the denominator, Assumption~\ref{ass:renyi_densities} ensures that $w>0$ and $0<\mathbb E_{q_0}[w]=p(D)<\infty$.
The strong law therefore applies to the sample means of $wH_i$ and $w$, showing that the estimator in Equation~\eqref{eq_renyi_path_gradient_estimator}
converges almost surely to $\frac{\partial}{\partial\eta_i} D_1$.

Now let $0<\alpha<1$ and define
\begin{align} \label{eq:renyi_weight_moment}
    M_\alpha(\boldsymbol\eta)
    &:=\mathbb E_{q_{\boldsymbol\eta}}[R_{\boldsymbol\eta}(\boldsymbol\theta)^\alpha]
      =\mathbb E_{q_0}[w(\mathbf z)^\alpha] \, .
\end{align}
Then Equation~\eqref{eq:renyi_divergence} becomes
\begin{align} \label{eq:renyi_unnormalized_target}
    D_\alpha(p_*\Vert q_{\boldsymbol\eta})
    &=\frac{\log M_\alpha(\boldsymbol\eta)}{\alpha(\alpha-1)}
      -\frac{1}{\alpha-1}\log p(D) \, .
\end{align}
The second term depends on the log marginal likelihood and $\alpha$, but
not on the normalizing flow parameters $\boldsymbol\eta$.

Using that 
\begin{align*} 
	\frac{\partial}{\partial {\boldsymbol{\eta}}} \log  \frac{p(f_{\boldsymbol{\eta}}(\mathbf{z}), D)}{q_{\boldsymbol{\eta}}(f_{\boldsymbol{\eta}}(\mathbf{z}))} = 
	\Big( \frac{\partial}{\partial {\boldsymbol{\theta}}}  \log \frac{p(\boldsymbol{\theta}, D)}{q_{\boldsymbol{\eta}}(\boldsymbol{\theta})}  \Big|_{\boldsymbol{\theta} = f_{\boldsymbol{\eta}}(\mathbf{z})}  \Big)  \Big(\frac{\partial}{\partial {\boldsymbol{\eta}}} f_{\boldsymbol{\eta}}(\mathbf{z}) \Big) 
	+ \frac{\partial}{\partial {\boldsymbol{\eta}}}  \log \frac{p(\boldsymbol{\theta}, D)}{q_{\boldsymbol{\eta}}(\boldsymbol{\theta})} \Big|_{\boldsymbol{\theta} = f_{\boldsymbol{\eta}}(\mathbf{z})} \, ,
\end{align*}
Using the dominant convergence theorem, Assumption~\ref{ass:renyi_total_domination} allows us to interchange derivative and expectation (see e.g. \citep[Appendix A.1]{DaudelRoueff2026v2}), so we have
\begin{align} 
    \frac{\partial}{\partial {\boldsymbol{\eta}}}  M_\alpha(\boldsymbol\eta)
    &=  \mathbb E_{q_0}[ \frac{\partial}{\partial {\boldsymbol{\eta}}}  R_{\boldsymbol\eta} 
        (f_{\boldsymbol\eta}(\mathbf z))^\alpha] \nonumber \\ 
    &=  \mathbb E_{q_0}[ \alpha w(\mathbf{z})^{\alpha - 1} \frac{\partial}{\partial {\boldsymbol{\eta}}}  R_{\boldsymbol\eta}
        (f_{\boldsymbol\eta}(\mathbf z))]  \nonumber \\ 
    &=  \mathbb E_{q_0}[ \alpha w(\mathbf{z})^{\alpha} \frac{\partial}{\partial {\boldsymbol{\eta}}}  \log R_{\boldsymbol\eta}
        (f_{\boldsymbol\eta}(\mathbf z))] \nonumber \\ 
    &=  \mathbb E_{q_0}[ \alpha w(\mathbf{z})^{\alpha}  \Big( \frac{\partial}{\partial {\boldsymbol{\theta}}}   \log \frac{p(\boldsymbol{\theta}, D)}{q_{\boldsymbol{\eta}}(\boldsymbol{\theta})}  \Big|_{\boldsymbol{\theta} = f_{\boldsymbol{\eta}}(\mathbf{z})}  \Big)  \Big(\frac{\partial}{\partial {\boldsymbol{\eta}}} f_{\boldsymbol{\eta}}(\mathbf{z}) \Big) ] \nonumber \\
    &\quad {}+ \mathbb E_{q_0}[ \alpha w(z)^{\alpha}  \frac{\partial}{\partial {\boldsymbol{\eta}}} \log \frac{p(\boldsymbol{\theta}, D)}{q_{\boldsymbol{\eta}}(\boldsymbol{\theta})} \Big|_{\boldsymbol{\theta} = f_{\boldsymbol{\eta}}(\mathbf{z})} ] \nonumber \\ 
 &=  \mathbb E_{q_0}[ \alpha w(\mathbf{z})^{\alpha}  \Big( \frac{\partial}{\partial {\boldsymbol{\theta}}}   \log \frac{p(\boldsymbol{\theta}, D)}{q_{\boldsymbol{\eta}}(\boldsymbol{\theta})} \Big|_{\boldsymbol{\theta} = f_{\boldsymbol{\eta}}(\mathbf{z})}   \Big)  \Big(\frac{\partial}{\partial {\boldsymbol{\eta}}} f_{\boldsymbol{\eta}}(\mathbf{z}) \Big) ] \nonumber \\
    &\quad {}- \mathbb E_{q_{\boldsymbol{\eta}}}[ \alpha R_{\boldsymbol{\eta}}(\boldsymbol{\theta})^{\alpha} q_{\boldsymbol{\eta}}(\boldsymbol{\theta})^{-1} \frac{\partial}{\partial {\boldsymbol{\eta}}} q_{\boldsymbol{\eta}}(\boldsymbol{\theta})]  \nonumber \\ 
&=  \mathbb E_{q_0}[ \alpha w(\mathbf{z})^{\alpha}  \Big( \frac{\partial}{\partial {\boldsymbol{\theta}}}   \log \frac{p(\boldsymbol{\theta}, D)}{q_{\boldsymbol{\eta}}(\boldsymbol{\theta})} \Big|_{\boldsymbol{\theta} = f_{\boldsymbol{\eta}}(\mathbf{z})}   \Big)  \Big(\frac{\partial}{\partial {\boldsymbol{\eta}}} f_{\boldsymbol{\eta}}(\mathbf{z}) \Big) ] \label{eq_first_expression_for_derivativeM} \\
    &\quad {}- \alpha \int  R_{\boldsymbol{\eta}}(\boldsymbol{\theta})^{\alpha} \frac{\partial}{\partial {\boldsymbol{\eta}}} q_{\boldsymbol{\eta}}(\boldsymbol{\theta}) d \boldsymbol\theta \, . \nonumber
\end{align}

On the other hand, using the product rule, we get
\begin{align} 
    \frac{\partial}{\partial {\boldsymbol{\eta}}}  M_\alpha(\boldsymbol\eta)
    &= \frac{\partial}{\partial {\boldsymbol{\eta}}}  \mathbb E_{q_{\boldsymbol\eta}}[R_{\boldsymbol\eta}(\boldsymbol\theta)^\alpha] \nonumber \\
    &= \int \frac{\partial}{\partial {\boldsymbol{\eta}}} \Big( q_{\boldsymbol\eta} (\boldsymbol\theta) R_{\boldsymbol\eta}(\boldsymbol\theta)^\alpha \Big) d \boldsymbol\theta \label{eq:renyi_density_interchange} \\
    &= \int R_{\boldsymbol\eta}(\boldsymbol\theta)^\alpha  \frac{\partial}{\partial {\boldsymbol{\eta}}} q_{\boldsymbol\eta} (\boldsymbol\theta)  +  q_{\boldsymbol\eta} (\boldsymbol\theta) \frac{\partial}{\partial {\boldsymbol{\eta}}} R_{\boldsymbol\eta}(\boldsymbol\theta)^\alpha d \boldsymbol\theta \nonumber \\
   &= \int R_{\boldsymbol\eta}(\boldsymbol\theta)^\alpha  \frac{\partial}{\partial {\boldsymbol{\eta}}} q_{\boldsymbol\eta} (\boldsymbol\theta)    - \alpha R_{\boldsymbol\eta}(\boldsymbol\theta)^\alpha  \frac{\partial}{\partial {\boldsymbol{\eta}}} q_{\boldsymbol\eta} (\boldsymbol\theta) d \boldsymbol\theta \, , \nonumber
\end{align}
and therefore
\begin{align} 
    \int  R_{\boldsymbol\eta}(\boldsymbol\theta)^\alpha  \frac{\partial}{\partial {\boldsymbol{\eta}}} q_{\boldsymbol\eta} (\boldsymbol\theta) d \boldsymbol\theta  = \frac{1}{1 - \alpha} \frac{\partial}{\partial {\boldsymbol{\eta}}}  M_\alpha(\boldsymbol\eta) \, . \label{eq_second_expression_for_derivativeM}
\end{align}
For the interchange of derivative and expectation in Equation~\eqref{eq:renyi_density_interchange}, we again used the dominant convergence theorem, but this time with Assumption~\ref{ass:renyi_density_domination}.

Putting Equations \eqref{eq_first_expression_for_derivativeM} and \eqref{eq_second_expression_for_derivativeM} together, we get:
\begin{align*} 
    \frac{\partial}{\partial {\boldsymbol{\eta}}}  M_\alpha(\boldsymbol\eta)
    &= (1 - \alpha) \mathbb{E}_{q_0}[ \alpha w(\mathbf{z})^{\alpha}  \Big( \frac{\partial}{\partial {\boldsymbol{\theta}}}   \log \frac{p(\boldsymbol{\theta}, D)}{q_{\boldsymbol{\eta}}(\boldsymbol{\theta})}\Big|_{\boldsymbol{\theta} = f_{\boldsymbol{\eta}}(\mathbf{z})}   \Big)  \Big(\frac{\partial}{\partial {\boldsymbol{\eta}}} f_{\boldsymbol{\eta}}(\mathbf{z}) \Big) ]  \, .
\end{align*}

As result, we get
\begin{align} \label{eq_renyi_path_gradient_exact}
    \frac{\partial}{\partial {\boldsymbol{\eta}}} D_\alpha(p_*\Vert q_{\boldsymbol\eta})
    &= \frac{\partial}{\partial {\boldsymbol{\eta}}} \frac{\log M_\alpha(\boldsymbol\eta)}{\alpha(\alpha-1)}  \nonumber \\
    &=- \frac{1}{M_\alpha(\boldsymbol\eta)} \mathbb{E}_{q_0}[  w(\mathbf{z})^{\alpha}  \Big( \frac{\partial}{\partial {\boldsymbol{\theta}}}   \log \frac{p(\boldsymbol{\theta}, D)}{q_{\boldsymbol{\eta}}(\boldsymbol{\theta})} \Big|_{\boldsymbol{\theta} = f_{\boldsymbol{\eta}}(\mathbf{z})}  \Big)  \Big(\frac{\partial}{\partial {\boldsymbol{\eta}}} f_{\boldsymbol{\eta}}(\mathbf{z}) \Big) ] \nonumber \\
    &=- \frac{1}{\mathbb E_{q_0}[w(\mathbf z)^\alpha]} \mathbb{E}_{q_0}[  w(\mathbf{z})^{\alpha}  \Big( \frac{\partial}{\partial {\boldsymbol{\theta}}}   \log \frac{p(\boldsymbol{\theta}, D)}{q_{\boldsymbol{\eta}}(\boldsymbol{\theta})} \Big|_{\boldsymbol{\theta} = f_{\boldsymbol{\eta}}(\mathbf{z})}  \Big)  \Big(\frac{\partial}{\partial {\boldsymbol{\eta}}} f_{\boldsymbol{\eta}}(\mathbf{z}) \Big) ]  \, .
\end{align}

Finally, we apply the strong law of large numbers
to the numerator and denominator of the estimator separately.  This requires that the 
absolute values of their summands are integrable (see e.g. \citep[Theorem~7.4, page 219]{DasGuptaEssentialAsymptotics}).
From Assumption~\ref{ass:renyi_densities} 
we have that $w>0$ almost surely, 
$\mathbb E_{q_0}[w(\mathbf z)]=p(D)<\infty$ and $p(D) > 0$.
Since $0<\alpha<1$, Jensen's inequality yields
\[
    0<M_\alpha(\boldsymbol\eta)
    =\mathbb E_{q_0}[w(\mathbf z)^\alpha]
    \leq p(D)^\alpha<\infty.
\]
For the numerator, the chain rule gives
\[
    w(\mathbf z)^\alpha H_i(\mathbf z)
    =\frac1\alpha\left.
        \frac{d}{dt}
        \left(
        \frac{p(f_{\boldsymbol\eta(t)}(\mathbf z),D)}
             {q_{\boldsymbol\eta}(f_{\boldsymbol\eta(t)}(\mathbf z))}
        \right)^\alpha
      \right|_{t=0}.
\]
Thus Assumption~\ref{ass:renyi_path_domination} implies $\mathbb E_{q_0}[|w(\mathbf z)^\alpha H_i(\mathbf z)|]<\infty$.
For the i.i.d. samples $\mathbf z_k\sim q_0$, the strong law of large numbers therefore gives
\begin{align*}
    \frac1n\sum_{k=1}^n w(\mathbf z_k)^\alpha
    &\xrightarrow[n\to\infty]{\mathrm{a.s.}}
      M_\alpha(\boldsymbol\eta),\\
    \frac1n\sum_{k=1}^n w(\mathbf z_k)^\alpha H_i(\mathbf z_k)
    &\xrightarrow[n\to\infty]{\mathrm{a.s.}}
      \mathbb E_{q_0}[w(\mathbf z)^\alpha H_i(\mathbf z)].
\end{align*}
Since the limit of the denominator, that is $M_\alpha(\boldsymbol\eta)$, is strictly positive, taking the ratio and
using Equation~\eqref{eq_renyi_path_gradient_exact} gives
\begin{align*}
    (\text{PathG}_\alpha)_i
    &=-\frac{n^{-1}\sum_{k=1}^n w(\mathbf z_k)^\alpha H_i(\mathbf z_k)}
             {n^{-1}\sum_{k=1}^n w(\mathbf z_k)^\alpha}\\
    &\xrightarrow[n\to\infty]{\mathrm{a.s.}}
      -\frac{\mathbb E_{q_0}[w(\mathbf z)^\alpha H_i(\mathbf z)]}
            {M_\alpha(\boldsymbol\eta)}
      =\frac{\partial}{\partial\eta_i}
        D_\alpha(p_*\Vert q_{\boldsymbol\eta}).
\end{align*}
This holds for all parameter coordinates $i$, proving the stated almost-sure convergence of the gradient vector.
\end{proof}

\renyiPathSnr*

\begin{proof}
Here we apply Theorem~1 of \citep{DaudelRoueff2026v2} to the self-normalized path
gradient estimator.  The pairs $(v_k,\omega_k)$ are i.i.d. samples each with the same distribution as $(v,\omega)$
defined above, and $\omega>0$ almost surely (due to $\mathbb E[\omega^{-\delta}]<\infty$).
Define
\[
    \bar v=\frac1n\sum_{k=1}^n v_k,
    \qquad
    \bar \omega=\frac1n\sum_{k=1}^n \omega_k,
    \qquad
    R_n=\frac{\bar v}{\bar \omega},
    \qquad
    \mu_v=\mathbb E[v],\quad \mu_\omega=\mathbb E[\omega].
\]
The assumed moment conditions are
\[
    \mathbb E[v^2]<\infty,
    \qquad
    \mathbb E[\omega^2]<\infty,
    \qquad
    \mathbb E[\omega^{-\delta}]<\infty
    \quad\text{for some }\delta>0.
\]

Theorem~1 of \citep{DaudelRoueff2026v2} studies ratios of the form
$\overline X_N/(\overline W_N)^\mu$.  Here $\mu$ is the denominator
exponent, distinct from the means $\mu_v$ and $\mu_\omega$.  Taking $X=v$,
$W=\omega=w(\mathbf z)^\alpha$, $N=n$, and $\mu=1$ makes their ratio exactly $R_n$.
Since $\text{PathG}_\alpha=-R_n$, its variance and SNR equal those of $R_n$.

The necessary assumptions for Theorem~1 (ii) and (iv) of \citep{DaudelRoueff2026v2} are fulfilled by 
noting that $\mathbb E[\omega^{-\delta}]<\infty$ implies the necessary lower-tail condition using Lemma~1 of \citep{DaudelRoueff2026v2},
and $\mathbb E[|v|\omega]<\infty$, since by the Cauchy-Schwarz inequality, we have $\mathbb{E}[ |v| \omega] \leq \sqrt{\mathbb{E}[v^2]} \sqrt{\mathbb{E}[\omega^2]}$.

Applying Theorem~1 (ii) of \citep{DaudelRoueff2026v2}, we get
\[
    \lim_{n \rightarrow \infty} n\left(\mathbb E[R_n]-\frac{\mu_v}{\mu_\omega}\right)
    =
    \frac{\mu_v\,\mathbb V[\omega]}{\mu_\omega^3}
    -\frac{\mathrm{Cov}(v,\omega)}{\mu_\omega^2} \, ,
\]
and, as a consequence, we have
\begin{align}
\mathbb{E}[R_n]
&=
\frac{\mu_v}{\mu_\omega}
+\frac{1}{n}
\left(
\frac{\mu_v\;\mathbb{V}[\omega]}{\mu_\omega^3}
-\frac{\mathrm{Cov}(v,\omega)}{\mu_\omega^2}
\right)
+o\!\left(\frac{1}{n}\right).
\label{eq:Ev_over_w}
\end{align}

For the variance, using Theorem~1 (iv) of \citep{DaudelRoueff2026v2}, we 
\[
    \lim_{n \rightarrow \infty}  n\,\mathbb V[R_n]
    =
    \frac{\mathbb V[\mu_\omega v-\mu_v \omega]}{\mu_\omega^4}.
\]

Factoring out $\mu_\omega$ in the nominator, we get
\begin{align}
\mathbb{V}[R_n]
=
\frac{1}{n} \frac{\mathbb{V}\!\left[v-\frac{\mu_v}{\mu_\omega}\omega\right]}{\mu_\omega^{2}} +o\!\left(\frac{1}{n}\right).
\end{align}
Since
\begin{align}
\mathbb{V}[v-\frac{\mu_v}{\mu_\omega}\omega]
&=\mathbb{V}[v] + \left(\frac{\mu_v}{\mu_\omega}\right)^2\,\mathbb{V}[\omega] -2\left(\frac{\mu_v}{\mu_\omega}\right)\,\mathrm{Cov}(v,\omega) \, ,
\label{eq:Var_v_mw_expand}
\end{align}
we get
\begin{align}
\mathbb{V}[R_n]
=
\frac{1}{n}\left(
\frac{\mathbb{V}[v]}{\mu_\omega^{2}}
+\frac{\mu_v^{2}\,\mathbb{V}[\omega]}{\mu_\omega^{4}}
-\frac{2\mu_v\,\mathrm{Cov}(v,\omega)}{\mu_\omega^{3}}
\right)
+o\!\left(\frac{1}{n}\right).
\label{eq:VarRn_expansion}
\end{align}
Finally, combining Equations \eqref{eq:Ev_over_w} and \eqref{eq:VarRn_expansion}, we get
\begin{align}
\text{SNR}(\text{PathG}_\alpha)
&= \frac{\mathbb E[R_n]^2}{\mathbb V[R_n]+\mathbb E[R_n]^2}
 =\left(1+\frac{\mathbb V[R_n]}{\mathbb E[R_n]^2}\right)^{-1} \nonumber \\
&=\left(1+ \frac{1}{n}\left(
\frac{\mathbb{V}[v]}{\mu_v^{2}}
+\frac{\mathbb{V}[\omega]}{\mu_\omega^{2}}
-\frac{2 \mathrm{Cov}(v,\omega)}{\mu_\omega \mu_v}
\right)
+o\!\left(\frac{1}{n}\right) \right)^{-1} \nonumber \\
&= 1-\frac{1}{n}\left(\frac{\mathbb{V}[v]}{\mu_v^2}+\frac{\mathbb{V}[\omega]}{\mu_\omega^2}-\frac{2\,\mathrm{Cov}(v,\omega)}{\mu_v\mu_\omega}\right)
+o\!\left(\frac{1}{n}\right) \, , \label{eq_snr_expansions}
\end{align}
where the last equality follows from the identity
\[
    \frac{1}{1+x}=1-x+\frac{x^2}{1+x} \, ,
\]
and for $|x|\leq 1/2$, the remainder satisfies
$|x^2/(1+x)|\leq 2x^2$, which gives
$(1+x)^{-1}=1-x+O(x^2)$ as $x\to0$.
Here,
\[
    x_n:=\frac{\mathbb V[R_n]}{\mathbb E[R_n]^2}=O(n^{-1}).
\]
Thus $|x_n|\leq 1/2$ for sufficiently large $n$, and the
reciprocal expansion has a remainder of order
$O(n^{-2})$. Note that $O(n^{-2}) \subseteq o(n^{-1})$.

Next, noting that $\mathbb E[v/\mu_v-\omega/\mu_\omega] = 0$, we can re-write Equation~\eqref{eq_snr_expansions} as
\begin{align*}
\text{SNR}(\text{PathG}_\alpha)
&=
1-\frac{1}{n}\left(\frac{\mathbb{V}[v]}{\mu_v^2}+\frac{\mathbb{V}[\omega]}{\mu_\omega^2}-\frac{2\,\mathrm{Cov}(v,\omega)}{\mu_v\mu_\omega}\right)
+o\!\left(\frac{1}{n}\right) \\
&=
1-\frac{1}{n}
\mathbb V\!\left[\frac{v}{\mu_v}-\frac{\omega}{\mu_\omega}\right]
+o\!\left(\frac{1}{n}\right) \\
&=
1-\frac{1}{n}
\mathbb E\!\left[
        \left(\frac{v}{\mu_v}-\frac{\omega}{\mu_\omega}\right)^2
     \right]
+o\!\left(\frac{1}{n}\right)
\end{align*}

Finally, using the definition from Equation \eqref{eq_def_v} and the independence across dimensions gives
$\mu_v=\mathbb E[\tilde s_\alpha(z)]\mathbb E[h(z)^\alpha]^{d-1}$, and from Equations \eqref{eq_def_omega} and \eqref{eq_independent_dim_assumption}, $\mu_\omega=\mathbb E[h(z)^\alpha]^d$. Plugging in the definition of $v(\mathbf z)$ and $\omega(\mathbf z)$, and using the independence across dimensions, we arrive at
\begin{align*}
\text{SNR}(\text{PathG}_\alpha)
&=
1-\frac{1}{n}
\mathbb E\!\left[
        \left(
        \left(
      \frac{\tilde s_\alpha(z_j)}{\mathbb E[\tilde s_\alpha(z)]}
      -\frac{h(z_j)^\alpha}{\mathbb E[h(z)^\alpha]}
    \right)
    \prod_{\ell\neq j}\frac{h(z_\ell)^\alpha}{\mathbb E[h(z)^\alpha]}
        \right)^2
     \right]
+o\!\left(\frac{1}{n}\right) \\
&=
1-\frac{1}{n}
\kappa_\alpha 
    \frac{\mathbb E[h(z)^{2\alpha}]^{(d - 1)}}{\mathbb E[h(z)^\alpha]^{2(d-1)}}
+o\!\left(\frac{1}{n}\right) \\
&=
1-\frac{1}{n}
\kappa_\alpha 
    u_\alpha^{d-1}
+o\!\left(\frac{1}{n}\right) \, ,
\end{align*}
where we defined $\kappa_\alpha := \mathbb E\!\left[
    \left(
    \frac{\tilde s_\alpha(z)}{\mathbb E[\tilde s_\alpha(z)]}
    -\frac{h(z)^\alpha}{\mathbb E[h(z)^\alpha]}
    \right)^2\right]$ and 
    $u_\alpha := \frac{\mathbb E[h(z)^{2\alpha}]}{\mathbb E[h(z)^\alpha]^2}$.
\end{proof}

\chiSquareAlpha*

\begin{proof}
Under the same assumptions as before, we can write the density ratio in one dimension as 
\begin{align*}
h(z) = \frac{p(\theta | D)}{q(\theta)} p(D)
\end{align*}
for $z, \theta \in \mathbb{R}$.
Define
\begin{align}
    M_\alpha&:=\int p(\theta | D)^\alpha q(\theta)^{1-\alpha}\,d\theta,
    \nonumber\\
    p_\alpha(\theta)&:=
    \frac{p(\theta | D)^\alpha q(\theta)^{1-\alpha}}{M_\alpha}.
    \label{eq:one_dimensional_geometric_density}
\end{align}

Since $z\sim q_0$ is transformed into $\theta\sim q$, for
$t\in\{\alpha,2\alpha\}$ we obtain
\begin{align*}
    \mathbb E_{z\sim q_0}[h(z)^t]
    &=\int q(\theta)
      \left(p(D) \frac{p(\theta | D)}{q(\theta)}\right)^t\,d\theta\\
    &=p(D)^t \int_S p(\theta | D)^t q(\theta)^{1-t}\,d\theta
      =p(D)^t M_t \, .
\end{align*}

Therefore $u_\alpha$ can be expressed as
\begin{align*}
u_\alpha = \frac{\mathbb E[h(z)^{2\alpha}]}{\mathbb E[h(z)^\alpha]^2} 
    =\frac{p(D)^{2\alpha}M_{2\alpha}}
           {(p(D)^\alpha M_\alpha)^2} 
    =\frac{M_{2\alpha}}{M_\alpha^2}.
\end{align*}
Using Equation~\eqref{eq:one_dimensional_geometric_density}, we also have
\begin{align}
    \int \frac{p_\alpha(\theta)^2}{q(\theta)}\,d\theta
    &=\frac{1}{M_\alpha^2}
      \int \frac{p(\theta | D)^{2\alpha}q(\theta)^{2-2\alpha}}{q(\theta)}\,d\theta \nonumber \\
    &=\frac{1}{M_\alpha^2} 
      \int p(\theta | D)^{2\alpha}q(\theta)^{1-2\alpha}\,d\theta \label{eq_frac_exp_u_alpha} \\
    &=\frac{M_{2\alpha}}{M_\alpha^2}=u_\alpha. \label{eq_frac_exp_u_alpha_final}
\end{align}
Finally, recall that the chi-square divergence of $p_\alpha$ from $q$ is
defined as
\begin{align*}
    \chi^2(p_\alpha\Vert q)
    :=\int \frac{\bigl(p_\alpha(\theta)-q(\theta)\bigr)^2}{q(\theta)}\,d\theta \, ,
\end{align*}
which can be rewritten as
\begin{align} \label{chi_square_def_variation}
    \chi^2(p_\alpha\Vert q)
    =\int \frac{p_\alpha(\theta)^2}{q(\theta)}\,d\theta  - 1 \, .
\end{align}
Using Equations \eqref{eq_frac_exp_u_alpha} and \eqref{chi_square_def_variation}, we arrive at
\begin{align*}
    u_\alpha = \chi^2(p_\alpha \Vert q) + 1 \, .
\end{align*}

\end{proof}

\snrAlphaComparison*

\begin{proof}
From Proposition~\ref{thm:renyi_path_snr}, we have
\begin{align*}
    \text{SNR}(\text{PathG}_\alpha)
    =1-\frac{1}{n}\kappa_\alpha u_\alpha^{d-1}+ o(n^{-1}) \, ,
\end{align*}
As a consequence, we have
\begin{align*}
    \text{SNR}(\text{PathG}_{\alpha_1}) - \text{SNR}(\text{PathG}_{\alpha_2}) =  \frac{1}{n} \Delta  + o(n^{-1}) \, ,
\end{align*}
where
\begin{align*}
    \Delta
    :=\kappa_{\alpha_2}u_{\alpha_2}^{d-1}-\kappa_{\alpha_1}u_{\alpha_1}^{d-1}
    =u_{\alpha_1}^{d-1}\bigl(\kappa_{\alpha_2}\rho^{d-1}-\kappa_{\alpha_1}\bigr) \, ,
\end{align*}
and $\rho:=\frac{u_{\alpha_2}}{u_{\alpha_1}}$. 
Therefore, for large enough $n$, if $\Delta > 0$, then $\text{SNR}(\text{PathG}_{\alpha_1}) > \text{SNR}(\text{PathG}_{\alpha_2})$.
By Lemma~\ref{cor_u_alpha_chi2}, $u_\alpha=1+\chi^2(p_\alpha\Vert q)$
for $\alpha\in\{\alpha_1,\alpha_2\}$.
And  by Lemma~\ref{lem_alpha_chi2}, we have 
$\chi^2(p_{\alpha_1}\Vert q)<\chi^2(p_{\alpha_2}\Vert q)$. Therefore, $\rho > 1$.

By assumption, we have that $\text{SNR}(\text{PathG}_{\alpha_2})<1$, and therefore, using Lemma \ref{lem_kappa_snr} that $\kappa_{\alpha_2} > 0$.
Therefore, there exists a finite $d_0$, such that for all $d \geq d_0$, we have 
\begin{align*}
\kappa_{\alpha_2}\rho^{d-1}-\kappa_{\alpha_1} > 0 \, ,
\end{align*}
showing that $\Delta > 0$.
\end{proof}

\begin{lemma} 
\label{lem_secant_slopes}
Let $0 \leq \alpha_1<\alpha_2$ and let $K:[0, 2\alpha_2]\to\mathbb R$
be strictly convex. Then
\begin{align} \label{ineq_lemma}
    \frac{K(\alpha_2)-K(\alpha_1)}{\alpha_2-\alpha_1}
    < \frac{K(2\alpha_2)-K(\alpha_1)}{2\alpha_2-\alpha_1}
    \leq \frac{K(2\alpha_2)-K(2\alpha_1)}{2(\alpha_2-\alpha_1)}.
\end{align}
\end{lemma}

\begin{proof}
The lemma can be derived from \citep[Exercise~3.1(b), p.~113]{boyd2004convex} as follows.
Set $a := \alpha_1$ and $c := 2\alpha_2$. The chord joining $(a,K(a))$ and
$(c,K(c))$ has slope $m := (K(c)-K(a))/(c-a)$. For any $t\in (a,c)$, we can write 
$t=(1-\lambda)a+\lambda c$, with $\lambda := (t-a)/(c-a)$ and $0 < \lambda < 1$. Due to the strict convexity of $K$, we have
\[
    K(t) <  (1-\lambda)K(a)+\lambda K(c)
        = K(a)+(t-a)m = K(c)-(c-t)m \, ,
\]
that is
\begin{align} \label{ineq_lemma_help1}
    K(t) <  K(a)+(t-a)m  \, ,
\end{align}
and
\begin{align} \label{ineq_lemma_help2}
    K(t) <   K(c)-(c-t)m \, .
\end{align}
For the first inequality in \eqref{ineq_lemma}, use \eqref{ineq_lemma_help1} with $t=\alpha_2$, to get
\[
    K(\alpha_2)<K(\alpha_1)+(\alpha_2-\alpha_1)m \, ,
\]
and therefore
\[
    \frac{K(\alpha_2) - K(\alpha_1)}{\alpha_2-\alpha_1} < \frac{K(c)-K(a)}{c-a} \, .
\]

Next, for the second inequality in \eqref{ineq_lemma}, we distinguish two cases, $\alpha_1 = 0$ (Case 1), and $\alpha_1 > 0$ (Case 2).

Case 1: The second inequality in \eqref{ineq_lemma} is trivially fulfilled. \\

Case 2: Use \eqref{ineq_lemma_help2} with $t=2\alpha_1$, to get
\[
    K(2 \alpha_1)<K(2 \alpha_2) - (2 \alpha_2 - 2 \alpha_1) m \, ,
\]
and therefore
\[
    \frac{K(2 \alpha_2) - K(2 \alpha_1)}{2 \alpha_2- 2 \alpha_1} > \frac{K(c)-K(a)}{c-a} \, .
\]
\end{proof}

\begin{lemma}
\label{lem_alpha_chi2}
Define $p_\alpha(\theta)$ as in Lemma~\ref{cor_u_alpha_chi2},
and let $0 \leq \alpha_1 < \alpha_2 \leq 1$, with the same assumptions as in Proposition~\ref{thm:renyi_path_snr}.
If $p(\theta | D)\neq q(\theta)$ on a set of positive Lebesgue measure, then
\begin{align*}
    \chi^2(p_{\alpha_1} \Vert q)
    < \chi^2(p_{\alpha_2} \Vert q) \, .
\end{align*}
\end{lemma}

\begin{proof}
Recall that $M_t=\int p(\theta\mid D)^t q(\theta)^{1-t}\,d\theta$.
We have $M_0=1$, and the factorization and finite second moment of $\omega$
at $\alpha=\alpha_2$ give $M_{2\alpha_2}<\infty$, as in the proof of
Lemma~\ref{cor_u_alpha_chi2}. For $0\leq s<t\leq 2\alpha_2$ and
$0<\lambda<1$, H\"older's inequality gives
\[
    M_{(1-\lambda)s+\lambda t}\leq M_s^{1-\lambda}M_t^\lambda.
\]
Taking $s=0$ and $t=2\alpha_2$ shows that all the normalizing constants on
this interval are finite. They are positive because both densities are positive
on their common support.
Equality in H\"older's inequality would require $p(\cdot\mid D)^s q^{1-s}$
and $p(\cdot\mid D)^t q^{1-t}$ to be proportional almost everywhere.
Since $s<t$, this would make $p(\cdot\mid D)$ and $q$ proportional as well.
Both integrate to one, so they would agree almost everywhere, contrary to the
hypothesis. Thus $K(t):=\log M_t$ is strictly convex on $[0,2\alpha_2]$.

Using Lemma~\ref{lem_secant_slopes}, we have
\begin{align*} 
    \frac{K(\alpha_2)-K(\alpha_1)}{\alpha_2-\alpha_1}
    < \frac{K(2\alpha_2)-K(2\alpha_1)}{2(\alpha_2-\alpha_1)} \, ,
\end{align*}
and therefore
\begin{align} \label{ineq_K}
    K(2\alpha_1)-2K(\alpha_1) < K(2\alpha_2)-2K(\alpha_2).
\end{align}
Recall that, due to Equations \eqref{eq_frac_exp_u_alpha_final} and \eqref{eq:u_alpha_chi2}, we have
\begin{align*}
    K(2\alpha)-2K(\alpha)
    =\log\!\left(\frac{M_{2\alpha}}{M_\alpha^2}\right)
    = \log(u_\alpha) = \log\!\bigl(1+\chi^2(p_\alpha\Vert q)\bigr) \, ,
\end{align*}
and therefore the inequality in \eqref{ineq_K} implies
\begin{align*}
\chi^2(p_{\alpha_1}\Vert q)<\chi^2(p_{\alpha_2}\Vert q) \, .
\end{align*}
\end{proof}

Next, we show that $\kappa_\alpha>0$ is equivalent to the path gradient
estimator not being deterministic.
\begin{lemma}
\label{lem_kappa_snr}
Let $0\leq\alpha\leq1$, assume 
the same assumptions as in 
Proposition~\ref{thm:renyi_path_snr}. 
Then, for every $n\geq1$ and $d\geq1$ for which
$\text{SNR}(\text{PathG}_\alpha)$ is defined,
\begin{align*}
    \kappa_\alpha>0
    \quad\Longleftrightarrow\quad
    \text{SNR}(\text{PathG}_\alpha)<1 \, .
\end{align*}
\end{lemma}

\begin{proof}
Recall that we defined 
\begin{align*}
\kappa_\alpha := \mathbb E\!\left[
    \left(
    \frac{\tilde s_\alpha(z)}{\mathbb E[\tilde s_\alpha(z)]}
    -\frac{h(z)^\alpha}{\mathbb E[h(z)^\alpha]}
    \right)^2\right] \, ,
\end{align*}  
     and 
 \begin{align*}
    \tilde s_\alpha(z) :=s(z)h(z)^{\alpha-1}\frac{\partial}{\partial\theta}h(z) \, .
 \end{align*}

Define $t(z):=\tilde s_\alpha(z)/h(z)^\alpha$ and
$c:=\mathbb E[\tilde s_\alpha(z)]/\mathbb E[h(z)^\alpha]\neq0$.
By the definition of $\kappa_\alpha$, we have $\kappa_\alpha=0$ if and only if
$\tilde s_\alpha(z)/\mathbb E[\tilde s_\alpha(z)]=h(z)^\alpha/\mathbb E[h(z)^\alpha]$
almost surely, that is, if and only if $t(z)=c$ almost surely.
Hence $\kappa_\alpha=0$ if and only if $t(z)$ is almost surely constant.
Since $t(z)=s(z)\,h(z)^{-1}\frac{\partial}{\partial\theta}h(z)$ does not
depend on $\alpha$, whether $\kappa_\alpha>0$ holds does not depend on $\alpha$
either.

Let $z_{k,j}$ denote the $j$-th component of $\mathbf z_k$.
Recall that $\omega(\mathbf{z}) = \Big( \prod_{j=1}^d h_j(z_j) \Big)^\alpha$. 
For i.i.d. samples $\mathbf z_k\sim q_0$, and $\omega_k=\omega(\mathbf z_k)$, for $k=1,\ldots,n$, 
Equation~\eqref{eq_renyi_path_gradient_estimator} then gives
\begin{align*}
    \text{PathG}_\alpha
    = -\frac{\sum_{k=1}^n \tilde s_\alpha(z_{k, j})\prod_{j'\neq j}h(z_{k, j'})^\alpha}{\sum_{k=1}^n \omega_k}
    = -\frac{\sum_{k=1}^n\omega_k\,t(z_{k,j})}{\sum_{k=1}^n\omega_k} \, .
\end{align*}
Since $\omega_k>0$, this is minus a weighted average of
$t(z_{1,j}),\ldots,t(z_{n,j})$. 

If $\kappa_\alpha=0$, then $t(z_{k,j})=c$ almost surely for all $n$ samples.
Hence $\text{PathG}_\alpha=-c$ almost surely, and 
$\text{SNR}(\text{PathG}_\alpha) = 1$.

If $\kappa_\alpha>0$, then $t(z)$ is not almost surely constant, so there
exists $b  \in \mathbb{R}$, such that $0<\mathbb P(t(z)\leq b)<1$.
Therefore, the event that all $n$ samples of $t(z_{k,j})$ are at most
$b$ and the event that all exceed $b$ have positive probability.
Since all weights are positive, their weighted average $-\text{PathG}_\alpha$
is at most $b$ on the first event and exceeds $b$ on the second.
Thus $\mathbb V[\text{PathG}_\alpha]>0$, and therefore
$\text{SNR}(\text{PathG}_\alpha)<1$.
\end{proof}

\section{Experimental Details} \label{app_experimental_details}
For all methods we use double precision on an NVIDIA RTX 6000 Ada Generation GPU.
Moreover, for all methods except SMC, we use PyTorch \citep{PaszkeEtAl2019} for the implementation without pre-compilation (eager mode), and the normflows package \citep{Stimper2023} for Real NVPs. We smoothly bound the output of each layer in the Real NVPs as proposed in \citet{Andrade2024b} to improve numerical stability. 
For parameters with domain in $\mathbb{R}_+$, like the the scale parameter in the Horseshoe prior, we use the softplus transformation to map to $\mathbb{R}$.
Line 4 and line 15 of of Algorithm \ref{alg_annealedRenyiDiv_with_path_gradients} are implemented using the bisection method.

\subsection{Adaptive Tempered Sequential Monte Carlo} \label{app_smc}
For each target, we use four independent SMC runs with $N=2500$ particles per run. 
We use BlackJAX's \texttt{adaptive\_tempered\_smc} routine, which chooses each inverse-temperature increment by bisection with a target effective sample size of $0.99N$ \citep{JasraEtAl2011}.
Each stage uses resampling and $20$ Hamiltonian Monte Carlo (HMC) transitions per particle. Each HMC transition uses $200$ leapfrog steps of size $10^{-3}$ with an identity mass matrix.
We cap each run at $200{,}000$ tempering stages. All four runs reached $\beta=1$ after $99$--$100$ stages for Many Well, $399$--$400$ for Bayesian Neural Network Regression, $75$--$76$ for Sparse Bayesian Logistic Regression, and $144$ for Bayesian Frequency Estimation.

\subsection{Runtime Analysis}

Table~\ref{tab_experiment_runtimes} summarizes the training/sampling times of all methods for the four target distributions.

\begin{table}[!htbp]
    \centering
    \caption{Wall-clock times in minutes for the target distributions: Many Well, Bayesian Frequency Estimation (Frequency), Bayesian Neural Network Regression (BNN), Sparse Bayesian Logistic Regression (Sparse). For all normalizing flow methods, we show the average $\pm$ standard deviations across all seeds. For SMC, we show the sampling time for all four chains.}
    \label{tab_experiment_runtimes}
    \small
    \setlength{\tabcolsep}{4pt}
    \begin{tabular}{@{}lrrrr@{}}
        \toprule
        Method & Many Well & BNN & Frequency & Sparse\\
        \midrule
        Ada-R\'enyi (annealed) & $132.76 \pm 1.00$ & $227.42 \pm 0.75$     & $132.72 \pm 1.40$ & $202.99 \pm 0.18$ \\
        Ada-R\'enyi            & $124.82 \pm 1.35$ & $197.49 \pm 0.21$     & $125.29 \pm 0.41$ & $200.97 \pm 0.28$ \\
        RKL (annealed)         & $137.59 \pm 0.45$ & $246.84 \pm 0.39$     & $138.22 \pm 0.59$ & $219.99 \pm 0.40$ \\
        RKL                    & $128.89 \pm 0.14$ & $217.32 \pm 0.14$     & $130.07 \pm 0.34$ & $217.75 \pm 0.29$ \\
        FKL (annealed)         & $134.56 \pm 0.33$ & $246.59 \pm 0.78$     & $135.67 \pm 0.22$ & $208.97 \pm 0.31$ \\
        FKL                    & $123.65 \pm 0.10$ & $202.19 \pm 0.19$     & $125.54 \pm 0.12$ & $204.98 \pm 0.28$ \\
        \midrule
        SMC         & $6.83$           & $2488.02$          & $26.00$           & $81.99$ \\
        \bottomrule
    \end{tabular}
\end{table}

\subsection{Number of Gradient Evaluations}

Table~\ref{tab_gradient_evaluations} compares the number of gradient evaluations of the log joint density $\log p(\boldsymbol{\theta}, D)$ for one training run of a normalizing flow and one SMC chain.
All normalizing flow methods evaluate the gradient at $n = 256$ samples in each of the $t_{\max} = 200{,}000$ iterations, which gives $200{,}000 \times 256 = 5.12 \times 10^7$ gradient evaluations per training run.
For SMC, each of the $N = 2{,}500$ particles requires $20 \times 200 = 4{,}000$ gradient evaluations per stage for the HMC transitions, plus one for initializing the HMC state, which gives $2{,}500 \times 4{,}001$ gradient evaluations per stage. Multiplying by the number of stages of each chain (Appendix~\ref{app_smc}) gives the SMC counts.

\begin{table}[!htbp]
    \centering
    \caption{Number of gradient evaluations of $\log p(\boldsymbol{\theta}, D)$ in millions, for one training run of a normalizing flow method and for a SMC run. A range shows the smallest and largest count among the four SMC chains.}
    \label{tab_gradient_evaluations}
    \small
    \setlength{\tabcolsep}{4pt}
    \begin{tabular}{@{}lrrrr@{}}
        \toprule
        Method & Many Well & BNN & Frequency & Sparse\\
        \midrule
        Normalizing flow & $51.2$ & $51.2$ & $51.2$ & $51.2$ \\
        SMC (one chain) & $990$--$1{,}000$ & $3{,}991$--$4{,}001$ & $1{,}440$ & $750$--$760$ \\
         \bottomrule
    \end{tabular}
\end{table}

\subsection{Data Generation for Bayesian Frequency Estimation} \label{app_data_gerantion_BFE}
We assume $m = 995$, and $n = 60$, and generate the data $\{(y_i,t_i,\mathbf{x}_i)\}_{i=1}^{60}$ as follows: 
\begin{enumerate}
\item Sample the entries of the regression coefficient matrix $\mathbf{X}=(x_{ij}) \in \mathbb{R}^{n \times m}$ independently from $\mathcal{N}(0,0.1^2/m)$.
\item Set $t_i=i+\delta_i$ for $i=0,\ldots,59$, with independent perturbations $\delta_i\sim\mathrm{Uniform}(-0.02,0.02)$.
\item Generate the response using $y_i= a \cos(2\pi f t_i)+\varepsilon_i$, with $a := 1$ and $f :=0.17$. That means all parameters except $a$ and $f$ are set to 0.
\end{enumerate}
Note that $\cos\!\bigl(2\pi(k \pm f)i\bigr) = \cos(2\pi f i)$, 
for $k, i \in \mathbb{N}$, but the prior for $f$ has only support in $[0.05,2]$.
Therefore, at integer times, there are four frequencies, namely $0.17$, $0.83$, $1.17$, and $1.83$ that produce identical cosine values.
Perturbing the times breaks this symmetry, yielding four separated modes for $f$ with unequal posterior masses.

\end{document}